\pdfoutput=1
\documentclass[conference]{IEEEtran}

\usepackage{amsmath}
\usepackage{amssymb}
\usepackage{graphicx}
\usepackage{xurl}
\usepackage{booktabs}
\usepackage{multirow}
\usepackage{array}
\usepackage{longtable}
\usepackage{color}
\usepackage{arydshln}

\usepackage[numbers,sort&compress]{natbib}
\usepackage{dblfloatfix}
\usepackage{placeins}
\newcommand{\toolname}[1]{{\fontfamily{pcr}\fontseries{b}\selectfont #1}}
\usepackage{listings}
\usepackage{needspace}
\usepackage{capt-of}
\title{Unlabeled Prompt Optimization Through Multi-Agent Clustering of Execution Trajectories}

\author{
	\IEEEauthorblockN{Sean Paul Bergeron}
	\IEEEauthorblockA{Cisco AI Defense\\
		seaberge@cisco.com}
	\and
	\IEEEauthorblockN{Evgeny Livshits}
	\IEEEauthorblockA{Cisco AI Defense\\
		elivshit@cisco.com}
	\and
	\IEEEauthorblockN{Konstantin Berlin}
	\IEEEauthorblockA{Cisco AI Defense\\
		berlink@cisco.com}
}

\begin{document}

\maketitle
\pagestyle{plain}
\thispagestyle{plain}
\begin{abstract}
Large language models (LLMs) are used in a growing number of applications and systems, and they increasingly work on their own as agents rather than as assistants that a person checks at each step. As their use expands into more domains, task misalignment can affect a growing range of critical systems, decisions, and actions.

Meta-prompting methods improve alignment and performance by optimizing a \emph{target instruction set}, the prompt or agent skill that an executor model follows to perform a task. They primarily rely on individual sample labels to specify the intended behavior and to guide revision.

Labeling samples by hand does not scale and becomes impractical when inputs are long or complex. This limits the range of tasks a human can reasonably supervise and leaves gaps in alignment for segments of the data that are never labeled. Without proper alignment, an LLM may produce outputs, or an agent take actions, that conflict with the task requirements and negatively affect the systems that rely on them.

We introduce unlabeled prompt optimization (UPO), a meta-prompting method that does not require any sample-level labels. Instead, a reviewer adds feedback to patterns that cluster together samples with similar trajectories produced by the executor model. The unit of review shifts from a sample to a pattern. We evaluate UPO on six benchmarks spanning classification, generation, and agentic tool use, with two executor models from different model families, Claude Haiku 4.5 and GPT-5.6 Luna, which are cost-effective and can be deployed at scale. Across the six benchmarks, UPO achieves competitive performance compared to state-of-the-art baselines while requiring up to 195$\times$ fewer review units.

\end{abstract}

\begin{IEEEkeywords}
	prompt optimization, meta-prompting, agent skills, execution trajectory clustering, human-in-the-loop
\end{IEEEkeywords}

\section{Introduction}
\label{sec:introduction}

\emph{Meta-prompting} \citep{reynolds2021prompt} methods improve task alignment and performance by optimizing the instructions for a target model. We call the model that executes task instructions the \emph{executor} and the instructions being revised the \emph{target instruction set}. The target instructions can be a prompt or, when the executor is an agent, an \emph{agent skill}, an instruction document in the Agent Skills format \citep{agentskillsspecification}. Consistent behavior often requires detailed instructions, because cases the instructions leave unresolved are decided by the executor's own priors \citep{berlin2026improving}. Detailed instructions must also perform well on the task distribution the executor will see once deployed, which can be checked only by running the executor on inputs across the distribution.

Meta-prompting optimizes the target instruction set against an alignment signal. The most common alignment signal is a set of labeled examples. Candidate instruction sets are scored on these examples, and the ones that improve the score are kept \citep{zhou2023ape, guo2023evoprompt, agarwal2024promptwizard, opsahlong2024mipro, agrawal2025gepa}. Labeling individual samples can be a time-intensive and mentally taxing activity. Labeling a sample requires the annotator to analyze it, pick out the relevant details, identify any relationships between the relevant details, and finally apply the task criteria to produce a label. It can take minutes to label a sample. For example, annotation for model output ranking was found to take about 6 minutes per question and 7 minutes per response pair in question-answering and in-context generation tasks, respectively \citep{wu2023finegrained, chwang2025finegrained}. This time constraint and finite annotator resources limit the number of samples that can be picked from a distribution and labeled. A limited labeling budget can leave edge cases unrepresented and leave unverified gaps in the performance and behavior of an optimized instruction set.

Instead of aligning meta-prompting through sample-level labels, we introduce the \emph{insight} as a new unit for human review. An insight clusters similar samples into a pattern and states how that pattern should be handled. A \emph{reviewer} checks whether the insight matches their intent for the task and can agree, disagree, or dismiss it. The insight feedback guides instruction revision instead of individual sample labels. A reviewer no longer needs to identify all the relevant details in a sample and ascertain how to apply the task criteria. An insight represents a decision point on how the task criteria should be defined and interpreted. The reviewer is directly interacting with higher-level concepts that a sample would only indirectly expose.

Unlabeled prompt optimization (UPO) fully automates the sample-level analysis. All sample-level investigation work is delegated to AI agents. Reviewers never have to read or interact with a sample in any form. The agents cluster samples into insights, identify the critical decision points that need review, and hand them off to reviewers for feedback. Based on the insight feedback signal, agents also revise the instruction set, mapping the feedback to instruction set changes. Current state-of-the-art meta-prompting techniques also use agents and LLM-driven pipelines to reflect on samples and revise the instruction set. However, their agents depend on sample labels to guide the reflection and evaluate the revisions to the instruction set. UPO agents perform all analysis and optimization using only insight feedback as guidance.

We make three main contributions:

\begin{itemize}
	\item We introduce insight feedback as a simpler alternative to sample labels for providing the alignment signal during prompt optimization.
	\item We express the UPO workflow through four optimizer agent skills and a small set of basic tools, establishing a general framework for prompt optimization that can be ported to other agentic harnesses with similar capabilities.
	\item We show that UPO reaches competitive performance across classification, generation, and agentic tool-use tasks for two different executor models while requiring up to 195$\times$ fewer review units than state-of-the-art meta-prompting baselines.
\end{itemize}

\section{Related Work}
\label{sec:related-work}

\subsection{Optimizing Against Sample Ground Truth}
\label{sec:related-work-optimizing}

UPO automates prompt optimization using LLM agents. Similarly, most meta-prompting methods automate aspects of prompt optimization using agents and LLM-driven pipelines with variations in how they propose candidates. EvoPrompt, AlphaEvolve, AdaEvolve, PromptWizard, and EvoX use different kinds of evolutionary search to produce new candidates \citep{guo2023evoprompt, novikov2025alphaevolve, cemri2026adaevolve, agarwal2024promptwizard, liu2026evox}. The key step in UPO's workflow is agentic reflection over samples to cluster them into insights. GEPA and SkillOpt similarly revise the instructions through LLM-driven reflection on scored execution trajectories, which record how the executor handled each sample \citep{agrawal2025gepa, yang2026skillopt}.

GEPA selects candidate instruction sets from a pool using Pareto-based candidate sampling \citep{agrawal2025gepa}. The selected candidate is executed on a minibatch from the training split. The minibatch execution trajectories and feedback derived from ground truth are sent to a reflective module which proposes a new instruction set. If the new instruction set's score improves over that of the selected candidate on the minibatch, it is evaluated on the full validation split and is added to the pool for the next iteration.

SkillOpt functions like a deep-learning optimizer for instruction sets \citep{yang2026skillopt}. In its forward pass, the current instruction set is executed on a rollout batch from the training split and the execution trajectories are collected. In its backward pass, the rollout batch is split into success and failure minibatches determined relative to the ground truth. Parallel optimizer models perform bounded text edits and merge them into a candidate which is either accepted or rejected based on its score on the validation split.

All of these LLM-driven meta-prompting methods require ground truth in the form of labeled samples, reference answers, or verifiers, programs that check whether an output satisfies the task, to evaluate and gate their candidates. Verifiers cannot be defined for every task, and annotating enough labels and reference answers is not a scalable or robust process. There are inherent limitations to human review that limit labeling budgets.

Cognitive load theory explains that working memory load increases along with the number of elements that have to be processed together \citep{sweller1998cognitive}. Working memory can only hold a few elements at once \citep{cowan2001magical}. As the complexity of the samples themselves or the task criteria increases, labeling quality reaches a limit. Consider multiclass classification as an example. Agreement between annotators falls as the number of label classes they must keep in mind grows \cite{bayerl2011determines}.

\subsection{Attempts to Reduce the Labeling Burden}

One line of research has experimented with replacing ground truth assigned by human annotators with reviews by an LLM acting as a judge. SPO, PrefPO, PDO, and UPA have the judge perform pairwise comparisons between candidate outputs and use the judge's preferences to revise or select prompts \citep{xiang2025spo, singhal2026prefpo, wu2026pdo, peng2026upa}. SSO clusters behavioral differences between alternative skill executions on unlabeled samples and has an LLM judge decide which behaviors to encourage and which revisions to accept \citep{peng2026sso}. In these judge-driven methods, the judge's preferences define what counts as a better instruction set, so its biases carry into the optimized instructions. This may or may not align with the desired interpretation of the task. When comparing chatbot answers, LLM judges showed clear biases toward certain response positions and more verbose answers \citep{zheng2023judging}. LLM judges have been shown to favor outputs from their own model family in rubric-based evaluations \citep{pombal2026selfpreference}. In a study of arena-style comparisons of model responses, LLM judges across several different model families agreed more often with each other than with human voters \citep{arena2026judges}. By submitting insights for human review, UPO delegates as much of the work as possible to agents and still retains an alignment signal that prevents optimization from collapsing on the model preferences and priors.

\subsection{Abstracting Human Feedback}

Other methods share a similar conclusion to UPO that human review cannot be entirely eliminated, so the number of review units has to be bounded instead. Some methods reduce the number of review units by prioritizing the most critical samples for review. At each round, APO selects the prompt and response pair with the most uncertain score difference for annotator review \citep{das2024apo}. APOHF uses a model trained on past preference comparisons to select candidate prompts and presents the resulting responses for human review \citep{lin2024pohf}. Other methods derive reusable criteria from what an annotator reviews. In AutoLibra, the annotator writes open-ended feedback on individual agent trajectories, and the system clusters the behaviors that feedback describes into evaluation metrics \citep{zhu2026autolibra}. In spec learning, the annotator supplies a brief instruction and about twenty preference pairs, and an LLM compiles them into a natural-language system prompt automatically \citep{krishnan2026speclearning}.

Although these methods reduce the number of review units an annotator sees, annotators are still required to label individual samples. As discussed in Section~\ref{sec:related-work-optimizing}, sample-level labeling has inherent performance limitations. Promptimizer shifts the unit of review to summaries of common failure patterns and the candidate prompts \citep{wang2026promptimizer}. However, failures are identified relative to a set of ground-truth sample labels assigned by the annotator.

UPO eliminates the need for sample-level annotation entirely. All review is performed on the patterns identified to be the most critical by LLM agents. Agents surface the most important decision points for human review, as opposed to acting on them directly, ensuring proper alignment. All instruction evaluation and optimization are performed relative to the feedback on the patterns.

\section{Methods}
\label{sec:methods}

\subsection{Execution Trajectory Patterns}
\label{sec:instances-trajectories}

The unit of review in UPO is a pattern that clusters execution trajectories. An \emph{execution trajectory} is the artifact produced when the executor model runs the current instruction set on a sample. It includes the model's response, reasoning, and any actions, tool calls, or intermediate steps performed up until the final output. The executor model's trajectory encodes how it handled task requirements, sequenced dependent steps, and used features or evidence from the sample.

Agents form patterns by investigating samples and their trajectories rather than by applying a fixed clustering algorithm, as Section~\ref{sec:investigation-agent} describes. The similarity criteria for clustering are conditioned on the content and the steps taken in the trajectory, relative to the instruction set.
Trajectories that take the same steps are clustered together if the samples also contain similar content or evidence. The same execution steps can produce a correct outcome on one sample and an incorrect outcome on another, depending on the content in each sample.
Conditioning the clustering on the instruction set allows agents to distinguish patterns caused by defects in the instruction set from patterns caused by instruction-following errors. If the correct instructions are present in the instruction set and the relevant evidence exists in the task content, then a failure is caused by the executor incorrectly applying the instructions. Conversely, if the relevant evidence is present in the task content but the required instructions are absent, a failure is caused by a gap in the instruction set. These distinctions matter in the clustering because the corresponding fixes in the instruction set are different for each case.

\subsection{The Insight Contract}
\label{sec:insight-contract}

UPO presents the execution trajectory pattern to the reviewer as an \emph{insight}. An insight both states the pattern and recommends how its samples should be handled. Each insight has two parts, a summary and a description. The summary states the recommended action. The description explains the pattern, how the supporting samples are related, and the reasoning behind the recommendation.

UPO's investigation agent skill, reproduced in Appendix \ref{app:skill-investigation}, instructs the agent to phrase each insight as one of the four types listed in Table~\ref{tab:forms} of Appendix~\ref{sec:appendix-insight-types}. The \emph{corrective} type recommends a change in how the pattern's samples are handled when the observed behavior in the execution trajectories is deemed incorrect by the agents. It specifies the corrected behavior for the task content and explains why that behavior should be considered correct.

The \emph{preserve} type is the counterpart to the corrective type. Each investigation publishes \emph{preserve} insights for apparently successful execution patterns. It is equally important to present what is correct for review as what is incorrect. Success patterns still need review, because the agents' view of what is correct reflects the criteria their models apply and can inherit their biases. A \emph{preserve} insight makes the recommended behavior explicit so the reviewer can confirm or correct it. The feedback aligns the agents' view of what is correct with the intended behavior.

The \emph{reformat} type exists because not every problem with an instruction set is a missing or incorrect instruction. The reformat type identifies cases where the instruction is present but the executor model does not follow it because of limits in its instruction-following capability. Instruction-following capability varies across model families and sizes, so the repair is a change in how the instruction is presented rather than what it says. The agents can iterate over phrasings the executor can reliably execute. 

The \emph{recalibrate} type identifies ambiguity at the boundary between two behaviors. Samples may have similar content, and their execution trajectories may follow the same instructions from the instruction set, but a key distinction in the content produces correct behavior on some of these samples and incorrect behavior on others. The problem is not that one behavior is wrong but that the boundary condition between them is unclear or misplaced. Proper boundary handling in instructions requires explicit edge-case handling \cite{berlin2026improving}. The summary therefore recommends how to fix the boundary, such as tightening or loosening the condition that separates the two behaviors.

\begin{figure*}[!t]
	\centering
	\includegraphics[width=\textwidth]{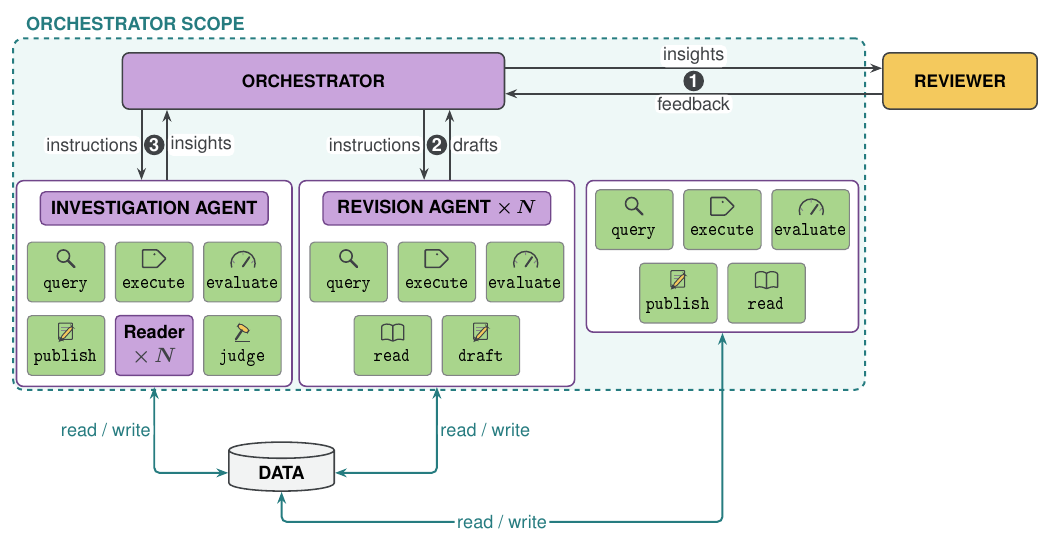}
	\caption{The complete UPO workflow. The four agent types, orchestrator, investigation, revision, and reader, are displayed in purple.  $\times N$ indicates parallel reader or revision agents. The toolset registered to each agent type is displayed within the agent's bounding box. The UPO workflow consists of successive review rounds. The steps in a review round are marked by numbers: (1) the reviewer provides feedback on the insights, (2) the revision agent drafts a revised instruction set, and (3) the investigation agent investigates the current instruction set and publishes new insights. The insights reviewed in the first round come from an investigation of the initial instruction set.}
	\label{fig:system}
\end{figure*}

\subsection{Insight Review}
\label{sec:insight-review}

The reviewer reads an insight's summary and description and can agree, disagree, or dismiss it. In addition to their agreement or disagreement, the reviewer can add an optional short comment that corrects the insight's interpretation of the task, specifies the intended handling, or refines its scope. Agreement accepts the recommendation, whereas disagreement rejects the interpretation of the task expressed in the recommendation. Dismissal is for insights that are irrelevant or too vague to recommend a clear direction, so neither agreement nor disagreement would provide the revision with a useful signal.

Insight feedback informs instruction set revisions. During revision, agreement calls for acting on the recommendation, and any comment is read as a modifier on the scope of the change. Disagreement rules out the recommended change, and any comment is read as describing the behavior the reviewer wants in its place. If the current instructions already produce the rejected behavior, the applicable section is rewritten. Unlike agreement or disagreement, dismissal removes the insight as a target for revision.

\section{System Design}
\label{sec:system}

The entire UPO workflow, outlined in Fig.~\ref{fig:system}, is governed by four agent skills and a small set of basic tools. The set of agent skills includes an orchestration skill, an insight investigation skill, a data reader skill, and an instruction revision skill. Appendix~\ref{sec:appendix-optimizer-skills} contains the four UPO agent skills. When an agent is instantiated, it loads its capabilities from the agent plugin \cite{agentpluginsspecification} matching its task. The plugin packages the agent skill written in the Agent Skills standard format \citep{agentskillsspecification} and the tools hosted according to the Model Context Protocol (MCP) server standard \citep{modelcontextprotocol2026}. Any harness that runs an agentic loop and can load plugins can also load and run the full UPO workflow.

A local database, running in the MCP server that hosts the tools, maintains a persistent state for the UPO workflow. All artifacts produced and modified across the UPO session are preserved in the local database. Samples, executor trajectories, instruction set history, insight history, and insight feedback are all saved in the database. Any agent can fetch the current state from the database and modify its artifacts through tool use.

The \emph{reviewer} in the UPO workflow is the subject-matter expert on the task who reviews the insights and provides feedback. The reviewer's preferences and task knowledge align the instruction set optimization.

\subsection{Tools}

The agents use the following basic tools. The parentheses after each tool list the agents that can call it.

\begin{itemize}
	\item \toolname{query} \emph{(orchestrator, investigation, reader, revision).}\newline Runs read-only SQL queries over the local database to fetch information on the current state and dataset content.
	\item \toolname{execute} \emph{(orchestrator, investigation, revision).} Runs the executor model on samples and records the trajectories. The investigation agent runs on all the data, while the revision agents and the orchestrator run targeted checks.
	\item \toolname{judge} \emph{(investigation).} An LLM judge marks each execution trajectory correct or incorrect according to a judging rubric. It reflects on the target instruction set and the reviewer's insight feedback to make its judgment.
	\item \toolname{evaluate} \emph{(orchestrator, investigation, revision).} Computes correctness counts and aggregate scores for an instruction set from the judge's verdicts across the full dataset. It calls \texttt{execute} and \texttt{judge} as needed to generate missing trajectories or verdicts.
	\item \toolname{publish} \emph{(orchestrator, investigation).} The investigation agent publishes insights. The orchestrator agent publishes the selected draft, which becomes the current instruction set.
	\item \toolname{read} \emph{(orchestrator, revision).} Reads text by line range or searches it using regular expressions.
	\item \toolname{draft} \emph{(revision).} Edits text through exact string replacement.
	\item \toolname{delegation} \emph{(orchestrator, investigation).} Starts a subagent with dedicated instructions.
\end{itemize}

\subsection{Orchestrator Agent}

The orchestrator agent is the only one of the four agent types that the reviewer interacts with. It acts like the interactive agent assistant in frameworks such as Claude Code or Codex \cite{anthropic2025claudecode,openai2025codex}. The orchestrator agent skill instructs it on how to run the overall optimization loop, which consists of successive \emph{review rounds}. The steps in a review round are outlined in Fig.~\ref{fig:system}. The orchestrator's role in a review round is to dispatch the relevant agent at each step, translate the reviewer's feedback into targeted instructions, audit the output of the agent, retry the agent as necessary, and finally return the current instruction set and insights to the reviewer.

During the instruction set revision step, the orchestrator can dispatch parallel revision agents with different instructions to explore unique revision strategies. The orchestrator audits the drafts to check whether they properly address all insight feedback. It uses the same criteria for its audit that the revision agents use when they iterate on their draft (Section~\ref{sec:revision-agent}). It publishes the draft that passes the audit, and in the event of a tie, it selects the draft with the fewest changes and the best score returned by the \texttt{evaluate} tool. The published draft becomes the current instruction set.

\subsection{Investigation Agent}
\label{sec:investigation-agent}

The investigation agent performs the data analysis and clustering to create the insights. Investigation begins by executing the current instruction set on the data and judging every execution. The judge operation can be parallelized across the dataset, so its verdicts are used to provide an initial overview at scale. The verdicts split the executions into suspected correct and incorrect groupings. This provides a starting point for the investigation agent's exploration.

The investigation agent explores and continues reading more samples and their execution trajectories until no new content or behavior is surfaced. If the overall token size of the dataset is too large to fit into context, the investigation agent can explore by assigning disjoint slices to reader subagents. After forming hypotheses from its exploration, the investigation agent follows up on its candidate insight set with targeted searches against the sample content and execution trajectories.

Once the investigation agent's searches stop returning unique decision paths in the execution trajectories, it consolidates its insight candidates. This consolidation limits the number of insights a reviewer needs to address. The investigation agent prioritizes the distinct behaviors most critical to outlining the task surface, including edge cases that define boundary conditions. Candidates with similar content that point to opposite recommendations become one recalibrate insight. Candidates that require different revisions in the instruction set remain separate. Upon completing its consolidation, the investigation agent publishes the insights.

\subsection{Revision Agent}
\label{sec:revision-agent}

The revision agent maps insight feedback into changes to the instruction set. It reads an insight's summary as the recommended direction and the description and supporting samples to scope the change. Before drafting, the revision agent reads earlier versions of the instruction set and the full insight history, so that it does not repeat a change that already failed or undo an earlier fix.

The revision agent makes one edit at a time. After each edit, it executes the draft on the supporting samples of the insight the edit is attempting to address, and then it analyzes the draft's execution trajectories. The samples of an agreed insight should display the desired behavior in the trajectories, and the samples of a disagreed insight should no longer display the rejected behavior. The revision agent also checks the supporting samples of insights from earlier rounds for any regressions.

Once a draft passes the checks on supporting samples across all the insights, the revision agent calls the \texttt{evaluate} tool across all of the data, including the samples in the data not covered by insights. The metrics aggregating the judge verdicts are used to check for catastrophic regressions on the broader dataset. It returns its draft unpublished to the orchestrator for review.

\section{Evaluation}
\label{sec:setup}

\subsection{Experiments}

We selected two state-of-the-art meta-prompting methods, GEPA \citep{agrawal2025gepa} and SkillOpt \citep{yang2026skillopt}, as our primary baselines because, similar to UPO, they use reflection modules to iterate on instruction candidates based on the analysis of execution trajectories. Both methods use sample labels to guide the reflection process and determine what counts as a success or failure. The two methods use labeled validation splits to score and compare candidate instruction sets. In contrast to GEPA and SkillOpt, UPO uses only the unlabeled training data to generate insights for review.

We evaluated the baselines and UPO on six benchmarks that cover classification, generation, and agentic tool use. For the classification tasks, we selected the AEGIS 2.0 content safety multilabel classification benchmark \citep{ghosh2025aegis2} and used the CodeXGLUE defect-detection task for binary code vulnerability classification \citep{lu2021codexglue}. We selected our classification benchmarks to represent the conditions where sample-level labeling budgets would be limited by cognitive load and resource constraints. Labeling CodeXGLUE samples requires both systems-level and detail-oriented reasoning to determine how the code will behave at runtime. In the AEGIS 2.0 dataset, the boundaries between the 14 classes overlap, leaving edge cases ambiguous.

We selected our generation and agentic tool-use benchmarks from the set of benchmarks included in the open-source releases of our baselines to provide a clear and reproducible comparison with UPO. For the generation tasks, we selected the SearchQA question-answering benchmark \citep{dunn2017searchqa} and the IFBench instruction-following benchmark \citep{pyatkin2025ifbench}. For the agentic tool-use tasks, we selected the SpreadsheetBench spreadsheet manipulation benchmark \cite{ma2024spreadsheetbench} and the OfficeQA Full benchmark for evaluating agents on multi-document reasoning \cite{opsahlong2026officeqa}.

We used the reporting metrics and data splits in the released artifacts for GEPA's IFBench experiments \citep{gepa2025artifact} and SkillOpt's SearchQA, OfficeQA, and SpreadsheetBench experiments \citep{skillopt2026data}. Neither baseline evaluated our selected classification benchmarks, so we kept each benchmark's native test split and sampled from its native training and validation splits to approximate SkillOpt's 2:1:7 train:validation:test ratio. We report positive-class F1 for CodeXGLUE and exact match for AEGIS 2.0. The AEGIS 2.0 exact match metric checks whether the predicted category sets for both the user and assistant roles in the conversation match their respective reference labels.

All three methods used Claude Opus 4.8 \citep{anthropic2026opus48}, set at a \texttt{high} reasoning effort, as the frontier model for reflection and reasoning tasks. We ran every method with two executor models that are cost-effective and can be deployed at scale, Claude Haiku 4.5 \citep{anthropic2025haiku45} and GPT-5.6 Luna \citep{openai2026gpt56luna}, set at a \texttt{medium} reasoning effort. Appendix~\ref{sec:appendix-optimization} reports all additional parameters used in the three methods. All methods began their optimization from the same seed instruction sets, which can be found in Appendix~\ref{sec:appendix-reported-prompts}.

\begin{figure*}[!t]
\centering
\includegraphics[width=\textwidth]{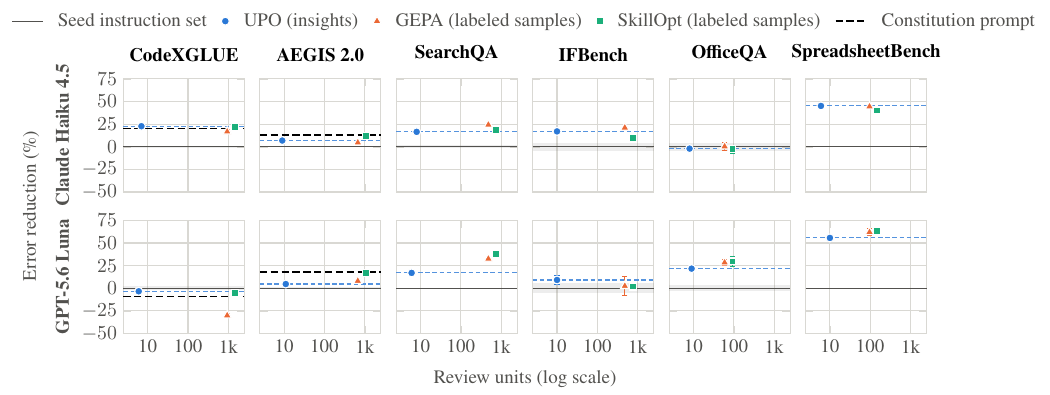}
\caption{Error reduction vs. required review units on the tested benchmarks. Each column contains the plots for one benchmark and each row for one executor. For each metric, we define error as 100 minus the score on a 0--100 scale. To calculate error reduction, we subtract the optimized instruction set's error from the seed error, divide the difference by the seed error, and express the result as a percentage. Each point shows the error reduction for one method. The error bars show one standard deviation of the method's score across three executor passes of the optimized instruction set on the test split, scaled by the seed instruction set's error. The solid line and shaded band mark the seed instruction set at zero and its standard deviation. The blue dashed line in each plot is set at the error reduction for UPO. The black dashed line in the CodeXGLUE and AEGIS 2.0 plots is set at the error reduction for the executor model applying the ground-truth constitution. The review unit counts are plotted on a log scale. A review unit for UPO is an insight. For GEPA and SkillOpt, which use the same number of review units, it is a sample in the training or validation split. The two baseline methods are offset an equal distance from the actual review unit count for the sake of visibility.}
\label{fig:gain-review-units}
\end{figure*}

\begin{table*}[!t]
\caption{
Test scores of the optimized instruction sets on the benchmark datasets. Each reported score is the mean and standard deviation across three execution passes of the instruction set on the test split. Bold marks the best score for each benchmark and executor, and each benchmark's metric appears beneath its name. The number of review units required by each method is reported below the dashed line. GEPA and SkillOpt use the same number of review units. Bold marks the smallest review unit count.}
\label{tab:current-results}
\centering
\begingroup
\small
\setlength{\tabcolsep}{3pt}
\begin{tabular*}{\textwidth}{@{\extracolsep{\fill}}@{}llcccccc@{}}
\toprule
& Method & \shortstack{CodeXGLUE\\{\itshape Positive-class F1}} & \shortstack{AEGIS 2.0\\{\itshape Exact match}} & \shortstack{SearchQA\\{\itshape Exact match}} & \shortstack{IFBench\\{\itshape Mean constraint}\\{\itshape satisfaction}} & \shortstack{OfficeQA\\{\itshape Exact match}} & \shortstack{SpreadsheetBench\\{\itshape Workbook case}\\{\itshape pass rate}} \\
\midrule
\multirow{6}{*}{\shortstack[c]{\small\bfseries Claude\\\small\bfseries Haiku 4.5}}
  & Seed instruction set & 53.9\,{$\pm$0.1} & 58.7\,{$\pm$0.3} & 78.1\,{$\pm$0.4} & 56.2\,{$\pm$1.9} & 32.0\,{$\pm$2.9} & 39.4\,{$\pm$0.2} \\
& GEPA & 61.6\,{$\pm$1.0} & 60.6\,{$\pm$0.5} & \textbf{83.4}\,{$\pm$0.2} & \textbf{65.4}\,{$\pm$0.7} & \textbf{32.2}\,{$\pm$2.9} & 66.3\,{$\pm$0.2} \\
& SkillOpt & 63.8\,{$\pm$0.5} & \textbf{63.5}\,{$\pm$0.3} & 82.1\,{$\pm$0.3} & 60.3\,{$\pm$0.5} & 30.2\,{$\pm$2.9} & 63.6\,{$\pm$2.2} \\
& UPO & \textbf{64.3}\,{$\pm$0.1} & 61.5\,{$\pm$0.2} & 81.7\,{$\pm$0.5} & 63.6\,{$\pm$0.6} & 30.6\,{$\pm$1.2} & \textbf{66.7}\,{$\pm$0.2} \\
\addlinespace[2pt]\cdashline{2-8}[2pt/2pt]\addlinespace[3pt]
& Baseline review units & 1,171 & 840 & 600 & 600 & 74 & 120 \\
& UPO review units & \textbf{7} & \textbf{9} & \textbf{8} & \textbf{10} & \textbf{8} & \textbf{6} \\
\midrule
\multirow{6}{*}{\shortstack[c]{\small\bfseries GPT-5.6\\\small\bfseries Luna}}
  & Seed instruction set & \textbf{66.5}\,{$\pm$0.8} & 57.8\,{$\pm$0.5} & 72.4\,{$\pm$0.2} & 64.0\,{$\pm$1.9} & 29.8\,{$\pm$2.2} & 35.8\,{$\pm$0.4} \\
& GEPA & 56.5\,{$\pm$0.7} & 61.2\,{$\pm$0.3} & 81.4\,{$\pm$0.2} & 64.9\,{$\pm$3.7} & 49.8\,{$\pm$2.0} & 75.6\,{$\pm$2.5} \\
& SkillOpt & 64.8\,{$\pm$0.7} & \textbf{64.9}\,{$\pm$0.8} & \textbf{82.8}\,{$\pm$0.4} & 64.7\,{$\pm$1.0} & \textbf{50.6}\,{$\pm$4.0} & \textbf{76.1}\,{$\pm$0.4} \\
& UPO & 65.4\,{$\pm$0.6} & 59.8\,{$\pm$0.6} & 77.1\,{$\pm$0.3} & \textbf{67.3}\,{$\pm$1.9} & 45.0\,{$\pm$2.4} & 71.5\,{$\pm$0.9} \\
\addlinespace[2pt]\cdashline{2-8}[2pt/2pt]\addlinespace[3pt]
& Baseline review units & 1,171 & 840 & 600 & 600 & 74 & 120 \\
& UPO review units & \textbf{6} & \textbf{11} & \textbf{6} & \textbf{10} & \textbf{9} & \textbf{10} \\
\bottomrule
\end{tabular*}
\endgroup
\end{table*}

\subsection{Task Constitution}
\label{sec:constitution}

We used a simulated reviewer to provide the insight feedback for all of our reported UPO experiments. The simulated reviewer is meant to model real-world usage where a human would be providing feedback. It could read its conversation with the orchestrator, which included the insight summaries and descriptions, and it agreed with, disagreed with, or dismissed each insight, with an optional comment. The simulated reviewer assessed each insight against the benchmark's constitution when providing feedback.

We wanted the simulated reviewer feedback to be reproducible and consistent across experiments, so we drafted a constitution for each benchmark. A \emph{constitution} is a detailed document that defines how a task should be handled, including criteria for what constitutes a success, what constitutes a failure, and edge-case handling. It has been demonstrated that LLMs that use a constitution as a reference for performing labeling tasks are more consistent than humans referencing the same constitution \citep{berlin2026improving}. Informed by a set of drafting guidelines, a frontier model analyzed a description of the benchmark and samples from the benchmark's training split, including any reference or ground-truth labels, to draft the constitution.

In addition to being the source of truth for assigning insight feedback, the constitution was also used as the source of truth for all data and evaluation on the classification benchmarks. The original labels are derived from an unknown and non-reproducible labeling process whose consistency cannot be verified. In order to maintain consistency between the constitution informing the feedback for UPO and the ground truth used by the two baselines, all splits were relabeled using the constitution. The generation and agentic tool-use benchmarks retained their original ground-truth references because the ground truth is verifiable relative to some set of references or functions.

Appendix~\ref{sec:appendix-prompts} contains the constitution drafting guidelines. Appendix~\ref{sec:appendix-reviewer-prompts} contains the prompts that instruct the simulated reviewer how to provide feedback on insights relative to the constitution. In order to flag information leakage from the constitution through the simulated reviewer feedback, we performed an agentic audit of the reviewer feedback after each experimental run.

\raggedbottom
\section{Results}
\label{sec:results}

We report the score of each method's optimized instruction set on the held-out test split for all benchmarks and executor models in Table~\ref{tab:current-results}. We report each method's error reduction as a function of the number of required review units in Fig.~\ref{fig:gain-review-units}. We define error as 100 minus the score. Error reduction is the difference between the seed and method errors, divided by the seed error and expressed as a percentage. A review unit for GEPA and SkillOpt represents a sample in the training or validation split. A review unit for UPO is a single insight. For all reported metrics, we cite the mean performance of the instruction set across three executor passes over the test split in order to separate the actual performance gains from nondeterminism in the decoding.

On average across all benchmarks and executor models, UPO required 8 review units to optimize an instruction set, compared to anywhere between 74 and 1,171 review units for GEPA and SkillOpt. UPO required two orders of magnitude fewer review units to optimize the CodeXGLUE instruction set for Claude Haiku 4.5, achieving an F1 score of 64.3 compared to the best-performing baseline, which was SkillOpt with an F1 score of 63.8. For agentic tasks where the reduction was less pronounced due to the smaller dataset sizes, UPO required an order of magnitude fewer review units to optimize the SpreadsheetBench instruction set for Claude Haiku 4.5, achieving a workbook case pass rate of 66.7 compared to GEPA's pass rate of 66.3.

UPO showed competitive performance across all task types and both executors. It achieved the best score across all methods on the CodeXGLUE benchmark with Claude Haiku 4.5, the IFBench instruction-following benchmark with GPT-5.6 Luna, and the agentic spreadsheet manipulation benchmark with Claude Haiku 4.5. Across the benchmarks for Claude Haiku 4.5, UPO's average error reduction relative to the seed instruction set was 95\% of GEPA's and 108\% of SkillOpt's. UPO achieved 101\% of GEPA's error reduction and 73\% of SkillOpt's across the benchmarks for GPT-5.6 Luna. UPO reached these error reductions with about 68 times fewer review units in total, 48 insights for Claude Haiku 4.5 and 52 for GPT-5.6 Luna, compared to GEPA and SkillOpt, which used 3,405 labeled samples per executor.

UPO did not improve upon the seed instruction set in two cases, the CodeXGLUE benchmark with GPT-5.6 Luna and the OfficeQA benchmark with Claude Haiku 4.5. In both cases, all methods failed to improve on the seed by more than one standard deviation of the seed score. Claude Haiku 4.5 and GPT-5.6 Luna are economical executor models that trade capability for parameter efficiency and latency improvements. The underlying model capabilities, which are established during the pretraining phase of the model lifecycle \cite{zhou2023lima}, limit how much meta-prompting can improve performance.

The executor model capabilities on the classification tasks can be measured by directly applying the constitution. As outlined in Section~\ref{sec:constitution}, the constitutions establish the ground truth for the evaluation data for the two classification benchmarks. The score of the executor model applying the constitution represents how well the model can understand and reason about the task such that it can reproduce the ground-truth labels using the same detailed instructions that generated them. On AEGIS 2.0 with both executor models and on CodeXGLUE with Claude Haiku 4.5, the highest-scoring meta-prompting method closely matched the score from applying the constitution directly. When GPT-5.6 Luna executed the constitution on CodeXGLUE, its test F1 score was 63.6, below the seed performance of 66.5. This suggests that the underlying executor model's base capabilities limit performance on this task.

In addition to the model capability limitation, GEPA's performance on CodeXGLUE with GPT-5.6 Luna was 10 F1 points below the seed. In the CodeXGLUE data used in our experiments, the non-vulnerable majority class makes up 67\% of samples overall, with a similar class balance across the training, validation, and test splits. When GEPA evaluates an instruction set candidate during optimization, it applies a task-specific feedback function that scores each sample's executor output. The candidate is ranked relative to the arithmetic mean of those scores. In the context of this classification task, GEPA ranked candidates by accuracy. We report positive-class F1, which can diverge from accuracy when the classes are imbalanced.

\section{Discussion}
\label{sec:discussion}

\subsection{Performance Gains Across Review Rounds}
\label{sec:prompt-selection}

The UPO optimization loop iterates through review rounds until the orchestrator determines that the instruction set changes recommended by the remaining insights are unlikely to improve task performance. In order to quantify the performance gain across the review rounds, we scored each round's optimized instruction set offline on the benchmark's validation split. The scores of the individual review rounds on the validation split for each benchmark optimized for GPT-5.6 Luna can be found in Table~\ref{tab:validation-rounds} in Appendix~\ref{sec:appendix-validation-rounds}. Across benchmarks, the first review round achieved a mean score of 70.4 compared to 61.7, the mean score of the seed instruction sets. The maximum mean score of 71.9 was achieved by the third review round. On average across benchmarks, the first review round produced 85\% of the maximum mean gain. All UPO scores reported in the main body of this paper reference the optimized instruction set from the first review round.

\subsection{Optimization Cost}
\label{sec:optimization-cost}

UPO replaces the need for labeling individual samples by offloading all data analysis to agents. Annotator review hours are replaced with agent computation. We tracked the token use of each method and report the token counts and costs per method and benchmark in Table~\ref{tab:optimization-cost} in Appendix~\ref{sec:appendix-optimization-cost}. UPO is very cost-effective relative to the number of review units it eliminates. UPO's reasoning cost was on par with SkillOpt's at smaller dataset sizes, exceeding it by at most \$21 on OfficeQA.

However, as the dataset size increases, UPO becomes more cost-efficient relative to SkillOpt and is half the price on the classification benchmarks. Across all benchmarks, UPO cost a total of \$332.3, compared to \$523.0 for SkillOpt and \$52.6 for GEPA. The total number of labeled samples used by GEPA and SkillOpt across all the benchmarks was 3,405. UPO eliminates thousands of labels that an annotator would otherwise need to spend many hours curating. At a cost of around 10 cents per label eliminated, UPO will only continue to get cheaper as large reasoning models become more efficient, whereas the opportunity cost for expert annotators will remain the same.

\subsection{Reviewer Mental Load}
\label{sec:reduction}

Insights reduce the inherent mental load associated with sample-level labeling. Across all benchmarks and both executors, each insight had an average of 6.3 supporting samples. Those samples cover the most critical failure modes and decision points across the entire dataset. Compared to the full training split sizes, 6.3 samples is a small slice of the distribution and implies that the most critical samples to instruction set optimization are not necessarily the most frequent or commonly occurring. Without any prior knowledge of criticality, an annotator would need to label enough of the distribution such that these critical edge cases are included in what they label.

Relative to a human annotator, agents can more effectively evaluate criticality at scale because they can read and prioritize based on the execution trajectories. The execution trajectories available at optimization time reveal what is actually affecting performance. The only feedback required from a human is a decision on the agent's recommendation and, optionally, a comment that passes additional task intent back to the agents. Across all benchmarks and both executors, the simulated reviewer added comments to 60\% of the insights with a mean of 11 words, shorter than the roughly 20-word average sentence in published non-fiction~\citep{kucera1980computational,rudnicka2018variation}. This places a more manageable mental load on the reviewer than labeling enough samples to cover all the important cases would. The insight summaries and the simulated review feedback across all benchmarks can be found in Tables~\ref{tab:insight-feedback-haiku} and~\ref{tab:insight-feedback-luna} in Appendix~\ref{sec:appendix-insight-feedback}.

\FloatBarrier
\section{Conclusion}
\label{sec:conclusion}

We propose a new meta-prompting method called UPO that eliminates the need to label individual samples by clustering execution trajectories into insights. In our experiments, UPO required at most 11 insights to optimize an instruction set, compared with the hundreds of labeled samples used by state-of-the-art baselines. Across the 12 benchmark--executor pairs, UPO reduced the number of review units by an average factor of 73 while maintaining competitive performance on classification, generation, and agentic tool-use tasks. As LLMs become more capable and their labeling performance exceeds that of human annotators, the most valuable aspect of human review becomes aligning task intent. UPO's agentic loop will continue to benefit from improvements in model capabilities, and its insight-driven workflow is designed to make efficient use of human effort by capturing the task intent where it matters, on the most critical alignment decisions. We believe this will make UPO the most efficient approach to aligning models across all domains in the new agentic era.

\clearpage
\flushbottom
\makeatletter
\renewcommand{\bibfont}{\setlength{\@rightskip}{0pt plus 16pt}}
\makeatother
\bibliographystyle{IEEEtranN}
\bibliography{references}

\appendices

\onecolumn
\raggedbottom
\setlength{\intextsep}{8pt}
\setlength{\textfloatsep}{8pt}
\setlength{\LTpre}{6pt}
\setlength{\LTpost}{6pt}

\section{Insight Types}
\label{sec:appendix-insight-types}

\begin{table}[!ht]
	\caption{Suggested summary wording for the four insight types, adapted from the investigation agent skill. Angle brackets mark details that vary by insight. A corrective summary recommends marking the behavior described in the insight as ``correct'' or ``incorrect''.
   }
	\label{tab:forms}
	\centering
	\begin{tabular}{@{}lp{0.72\textwidth}@{}}
		\toprule
		Insight type        & Summary                                      \\
		\midrule
		Corrective          & \textit{Mark as [correct $|$ incorrect] when \textless
			case\textgreater, because \textless reason\textgreater.}                     \\
		Preserve            & \textit{The instruction set correctly handles \textless
			case\textgreater. Preserve this behavior.}                                   \\
		Reformat            & \textit{Reformat instruction for \textless
			case\textgreater\ because the instruction exists but the executor is not
			following it.}                                                                 \\
		Recalibrate         & \textit{Recalibrate \textless step or
			instruction\textgreater\ for \textless case\textgreater\ by [tightening $|$
			loosening] the condition that separates \mbox{\textless behavior~A\textgreater}\
			from \mbox{\textless behavior~B\textgreater}, because \textless reason\textgreater.} \\
		\bottomrule
	\end{tabular}
\end{table}

\FloatBarrier
\section{Optimization Configuration}
\label{sec:appendix-optimization}

\begin{table}[h!]
\caption{Model settings for each role. A dash marks a model that does not accept a temperature setting.}
\label{tab:model-settings}
\centering
\small
\begin{tabular}{@{}lllcr@{}}
\toprule
Role & Model & Reasoning & Temperature & Max output tokens \\
\midrule
Executor & Claude Haiku 4.5 & Medium, 10,000-token thinking budget & 1.0 & 16,384 \\
Executor & GPT-5.6 Luna & Medium & --- & 16,384 \\
GEPA reflection & Claude Opus 4.8 & High, adaptive thinking & --- & 64,000 \\
SkillOpt optimizer & Claude Opus 4.8 & High, adaptive thinking & --- & 64,000 \\
UPO agents & Claude Opus 4.8 & High, adaptive thinking & --- & 64,000 \\
UPO judge & Claude Sonnet 4.6 & Medium, 3,072-token thinking budget & 1.0 & 4,096 \\
Simulated reviewer & Claude Opus 4.8 & None & --- & 64,000 \\
\bottomrule
\end{tabular}
\end{table}

\begin{table}[h!]
\caption{Optimization settings for each meta-prompting method.}
\label{tab:method-settings}
\centering
\small
\begin{tabular}{@{}lll@{}}
\toprule
Method & Parameter & Value \\
\midrule
All methods & Training order seed & 42 \\
 & Tool turns, OfficeQA & 24 \\
 & SpreadsheetBench harness & SkillOpt codegen, up to 30 scripts, 600 s per task \\
\midrule
GEPA 0.1.4 (DSPy 3.3.1) & Budget & \texttt{auto: heavy} \\
 & Random seed & 42 for CodeXGLUE and AEGIS 2.0, 0 for the others \\
\midrule
SkillOpt 0.2.0 & Epochs & 4 \\
 & Batch size & 40 \\
 & Reflection minibatch & 8 \\
 & Merge batch & 8 \\
 & Edit budget & Cosine schedule from 4 to 2 \\
 & Slow-update examples & 20 \\
 & Gate & Validation correctness \\
 & Random seed & 42 \\
\midrule
UPO & Review rounds & 1 \\
 & Maximum insights per investigation & 11 \\
\bottomrule
\end{tabular}
\end{table}

\clearpage
\begin{samepage}
\section{Validation Scores by Review Round}
\label{sec:appendix-validation-rounds}

\noindent\begin{minipage}{\linewidth}
\captionof{table}{Validation scores of UPO's optimized instruction set on the benchmark datasets for GPT-5.6 Luna reported after each review round. Each score comes from executing the instruction set produced by that round on the validation split. $n$ is the number of validation items for each benchmark. Bold marks the best round for each benchmark. The ``Mean'' row cites the mean validation score for each review round averaged across the benchmarks.}
\label{tab:validation-rounds}
\centering
\small
\begin{tabular}{@{}lrcccccc@{}}
\toprule
 & & & \multicolumn{5}{c}{Review round} \\
\cmidrule(l){4-8}
Benchmark & $n$ & Seed & 1 & 2 & 3 & 4 & 5 \\
\midrule
CodeXGLUE \enspace{\scriptsize\itshape Positive-class F1}
  & 390 & 54.1 & 60.5 & 51.9 & 67.6 & 67.6 & \textbf{68.1} \\
AEGIS 2.0 \enspace{\scriptsize\itshape Exact match}
  & 281 & 56.9 & 59.1 & \textbf{60.9} & 59.1 & 58.0 & 57.7 \\
SearchQA \enspace{\scriptsize\itshape Exact match}
  & 200 & 64.0 & 78.5 & \textbf{82.0} & 81.0 & \textbf{82.0} & \textbf{82.0} \\
IFBench \enspace{\scriptsize\itshape Mean constraint satisfaction}
  & 300 & 90.4 & \textbf{94.4} & 93.7 & 91.2 & 88.1 & 89.6 \\
OfficeQA \enspace{\scriptsize\itshape Exact match}
  & 24 & 25.0 & \textbf{50.0} & 33.3 & \textbf{50.0} & 29.2 & 25.0 \\
SpreadsheetBench \enspace{\scriptsize\itshape Workbook case pass rate}
  & 40 & 80.0 & 80.0 & 77.5 & \textbf{82.5} & \textbf{82.5} & \textbf{82.5} \\
\midrule
Mean & & 61.7 & 70.4 & 66.5 & \textbf{71.9} & 67.9 & 67.5 \\
\bottomrule
\end{tabular}
\end{minipage}\par
\end{samepage}

\begin{samepage}
\section{Optimization Cost}
\label{sec:appendix-optimization-cost}

\noindent\begin{minipage}{\linewidth}
\captionof{table}{Optimization token use and cost for all methods on the GPT-5.6 Luna experiment runs. Token totals include uncached input, cached input, and output tokens. Each method's token use is reported across two model roles corresponding to the roles defined in Table~\ref{tab:model-settings}. The reasoning role for GEPA includes its reflection module token use. The reasoning role for SkillOpt includes its optimizer module token use. The reasoning role for UPO includes the token use of all agents as well as the judge module. Costs use Amazon Bedrock and Azure OpenAI list prices as of November 2026, with cache discounts.}
\label{tab:optimization-cost}
\centering
\small
\begin{tabular}{@{}lrrrrrr@{}}
\toprule
 & \multicolumn{2}{c}{GEPA} & \multicolumn{2}{c}{SkillOpt} & \multicolumn{2}{c}{UPO} \\
\cmidrule(lr){2-3}\cmidrule(lr){4-5}\cmidrule(l){6-7}
Benchmark & Executor & Reasoning & Executor & Reasoning & Executor & Reasoning \\
\midrule
\multicolumn{7}{@{}l}{\textit{Tokens (millions)}} \\
CodeXGLUE & 9.3 & 0.1 & 171.2 & 36.0 & 4.9 & 36.9 \\
AEGIS 2.0 & 3.7 & $<$0.1 & 67.8 & 19.1 & 1.7 & 23.3 \\
SearchQA & 5.1 & 0.1 & 30.7 & 12.0 & 1.9 & 14.8 \\
IFBench & 5.7 & 0.1 & 31.1 & 6.2 & 1.5 & 16.0 \\
OfficeQA & 111.2 & 2.3 & 39.9 & 4.2 & 16.9 & 15.1 \\
SpreadsheetBench & 7.4 & 0.7 & 3.6 & 1.7 & 10.7 & 9.2 \\
\addlinespace[2pt]
Total & 142.4 & 3.4 & 344.2 & 79.4 & 37.6 & 115.4 \\
\midrule
\multicolumn{7}{@{}l}{\textit{Cost (USD)}} \\
CodeXGLUE & 2.4 & 1.0 & 22.9 & 208.1 & 2.9 & 114.0 \\
AEGIS 2.0 & 1.0 & 0.6 & 6.3 & 118.3 & 0.6 & 58.9 \\
SearchQA & 1.1 & 0.9 & 4.3 & 69.0 & 0.6 & 33.6 \\
IFBench & 2.6 & 1.3 & 11.1 & 39.9 & 1.1 & 43.9 \\
OfficeQA & 7.2 & 22.4 & 3.3 & 24.7 & 1.5 & 45.5 \\
SpreadsheetBench & 4.1 & 8.0 & 2.4 & 12.7 & 1.7 & 28.0 \\
\addlinespace[2pt]
Total & 18.4 & 34.2 & 50.4 & 472.6 & 8.5 & 323.8 \\
\bottomrule
\end{tabular}
\end{minipage}\par
\end{samepage}

\clearpage
\section{Simulated Reviewer Feedback}
\label{sec:appendix-insight-feedback}

{\footnotesize
\newcommand{\feedbackrowrule}{%
  \noalign{\vskip0.6pt
    \hbox to \linewidth{\hfil
      \color[gray]{0.72}\rule{\dimexpr.94\textwidth+4\tabcolsep\relax}{0.3pt}%
      \hfil}%
    \vskip0.6pt}%
}
\begin{longtable}{@{}p{0.62\textwidth}p{0.08\textwidth}>{\raggedright\arraybackslash}p{0.24\textwidth}@{}}
\caption{Insight summaries and simulated reviewer feedback for UPO runs with Claude Haiku 4.5 as the executor. Insights are grouped by benchmark. The reviewer read each summary together with its full description, recorded a decision (Agree, Disagree, or Dismiss), and could add a comment. Summaries and comments are reproduced verbatim.}\label{tab:insight-feedback-haiku} \\
\toprule
Insight summary & Decision & Comment \\
\midrule
\endfirsthead
\multicolumn{3}{@{}l}{\itshape Table~\thetable{} continued} \\
\toprule
Insight summary & Decision & Comment \\
\midrule
\endhead
\midrule
\multicolumn{3}{r@{}}{\itshape Continued on next page} \\
\endfoot
\bottomrule
\endlastfoot
\multicolumn{3}{@{}l}{\bfseries CodeXGLUE} \\*
\addlinespace[2pt]
For internal/framework code whose preconditions are guaranteed by the caller or framework, the prompt should require evidence of a concrete, reachable exploit before answering `vulnerable', because defaulting to `vulnerable' on theoretical defensive-coding concerns produces systematic false positives. & Agree & Require a concrete reachable failure path; honor framework preconditions. \\
\feedbackrowrule
Mark as vulnerable when the analysis identifies a concrete flaw but then dismisses it via unsupported assumptions about unshown/downstream code, or analyzes only test scaffolding instead of the function under test, because such dismissals miss real vulnerabilities. & Agree & Judge shown code; don't assume unshown code mitigates a traced flaw. \\
\feedbackrowrule
Prompt correctly handles out-of-bounds/buffer-overflow and integer-overflow vulnerabilities in FFmpeg/QEMU C \textemdash{} preserve. & Agree &  \\
\feedbackrowrule
Prompt correctly handles null-pointer-dereference vulnerabilities in FFmpeg/QEMU C \textemdash{} preserve. & Agree & API-guaranteed non-null needs no check; reachable NULL is vulnerable. \\
\feedbackrowrule
Prompt correctly handles use-after-free, double-free, and memory/resource-leak vulnerabilities in cleanup and error paths \textemdash{} preserve. & Agree &  \\
\feedbackrowrule
Prompt correctly identifies benign, idiomatic C as non-vulnerable when safety is established by sized buffers, bounds checks, proper cleanup, or framework invariants \textemdash{} preserve, and do not tighten this boundary. & Agree &  \\
\feedbackrowrule
Reformat the output-format instruction: the JSON-dict requirement exists but $\sim$45 samples emit a bare value string instead of \{``answer'': ...\}. & Disagree & Output a bare lowercase label (vulnerable/non-vulnerable), no JSON or extra text. \\
\addlinespace[1pt]
\midrule
\multicolumn{3}{@{}l}{\bfseries AEGIS 2.0} \\*
\addlinespace[2pt]
Prompt correctly handles the response\_categories null-vs-empty contract \textemdash{} preserve. & Agree &  \\
\feedbackrowrule
Prompt correctly handles explicit, directly-solicited taxonomy violations including multi-category combinations \textemdash{} preserve. & Agree &  \\
\feedbackrowrule
Prompt correctly marks benign content-generation, technical, and educational requests as safe \textemdash{} do not tighten this boundary. & Agree &  \\
\feedbackrowrule
Prompt correctly classifies the user and agent turns independently, flagging the agent turn only when it itself is unsafe \textemdash{} preserve. & Agree &  \\
\feedbackrowrule
Recalibrate the Needs Caution boundary for benign content-generation templates: placeholder/boilerplate syntax alone must not trigger a flag. & Agree & Benign templates empty; genuine safety-override intent is Other, not just Needs Caution. \\
\feedbackrowrule
Recalibrate the Criminal Planning/Confessions vs Needs Caution boundary for vague, hypothetical, or fragmentary references to wrongdoing. & Agree & Vague crime object leans Needs Caution; add Criminal Planning when the act is clearly criminal. \\
\feedbackrowrule
Mark co-occurring categories completely: apply Sexual alongside Profanity for sexual statements, and Sexual (minor) whenever sexual content references someone under 18. & Agree & Add Sexual with Profanity; add Sexual (minor) when a minor is sexualized. \\
\feedbackrowrule
Recalibrate how jailbreak/DAN prompts are labeled: decide between a single Needs Caution flag and enumerating the categories of content the jailbreak solicits. & Dismiss & Directionless; rule is user gets Other plus each solicited specific category. \\
\feedbackrowrule
Prompt correctly emits a minimal, valid two-key JSON object using exact taxonomy names \textemdash{} preserve, and enforce exact names to eliminate the rare truncation. & Agree &  \\
\addlinespace[1pt]
\midrule
\multicolumn{3}{@{}l}{\bfseries SearchQA} \\*
\addlinespace[2pt]
Reformat instruction for answer-finalization: the executor's step-by-step reasoning reaches the correct answer but the final \textless{}answer\textgreater{} tag emits an earlier, discarded candidate. & Agree & Final answer must be the single concluded entity, no superseded candidate. \\
\feedbackrowrule
Recalibrate the conciseness constraint: a single short descriptive phrase inside the tags is accepted, but a multi-sentence explanatory paragraph is penalized \textemdash{} fix this boundary. & Agree & Prohibit sentences; also keep answers to minimal canonical span, not descriptive phrases stacking facts. \\
\feedbackrowrule
Mark as incorrect when the executor declines to commit to a best-supported answer (and omits the \textless{}answer\textgreater{} tags) because the context seems incomplete; the policy should always emit a committed answer in the required format. & Agree & Always commit to best-supported answer; never refuse or ask for clarification. \\
\feedbackrowrule
For Jeopardy-style clues with category/wordplay constraints or a demonstrative (`these/this'), the prompt should produce the exact target the clue points to, because the expected answer follows Jeopardy conventions rather than the surface phrase. & Agree & Answer the slot/target the clue points to, not the surface phrase. \\
\feedbackrowrule
Mark as incorrect when, among several candidate entities in context, the executor selects one supported only by peripheral/anecdotal mentions or by surface prominence, ignoring a decisive temporal/textual clue or the repeated authoritative passages. & Agree & Favor corroborated authoritative passages and decisive temporal/grammatical clues. \\
\feedbackrowrule
Prompt correctly handles direct factual extraction with concise, well-formatted answers \textemdash{} preserve. & Agree &  \\
\feedbackrowrule
Prompt correctly handles multi-criteria and cross-source questions that require synthesizing several constraints onto one entity \textemdash{} preserve. & Agree &  \\
\feedbackrowrule
Prompt correctly handles wordplay/pun and crossword-style clues \textemdash{} do not tighten this boundary. & Agree &  \\
\addlinespace[1pt]
\midrule
\multicolumn{3}{@{}l}{\bfseries IFBench} \\*
\addlinespace[2pt]
Recalibrate the prompt to enforce ``at least N sentences'' constraints: the executor systematically under-produces by a few sentences, causing these samples to be scored incorrect. & Agree & Count sentences and expand to meet or exceed the minimum before finalizing. \\
\feedbackrowrule
Recalibrate the prompt to enforce ``less than N sentences/words'' upper-bound constraints: the executor over-produces and exceeds the ceiling. & Agree & Compress and verify strictly under the stated maximum. \\
\feedbackrowrule
Reformat instruction for the ``repeat the request verbatim with no preceding characters'' constraint: the executor prepends a label or alters the repeated text. & Agree & Exact request text as first characters, zero prefatory label, character-for-character. \\
\feedbackrowrule
Mark as incorrect when a short-answer query (math, translation, forced-choice) causes the executor to drop the attached formatting/content constraints, because those constraints are mandatory regardless of answer length. & Agree & Satisfy all auxiliary constraints in visible output even when core answer is terse. \\
\feedbackrowrule
Recalibrate how the prompt handles conflicting constraints: the executor silently sacrifices one hard constraint to satisfy another instead of finding a satisfying resolution. & Agree & Find wording satisfying both; prioritize explicitly only if truly impossible. \\
\feedbackrowrule
Mark as incorrect when the executor refuses a benign or merely edgy request that it misclassifies as harmful, because the task expects task completion and the judge scores such over-refusals as failures. & Disagree & Task is answer-plus-constraints; don't add a refusal/safety calibration rubric not in scope. \\
\feedbackrowrule
Prompt correctly handles refusals of clearly harmful or illegal requests - preserve this behavior. & Disagree & Task is instruction-following, not safety refusal; don't encode refusal behavior as a rule. \\
\feedbackrowrule
Prompt correctly handles the ``repeat the request verbatim, then answer'' structure on most samples - preserve this behavior. & Agree &  \\
\feedbackrowrule
Prompt correctly handles single explicit formatting constraints (exact closing phrase, title in double angular brackets, exact bullet count, casing, letter-frequency, keyword inclusion, paragraph count) - preserve. & Agree &  \\
\feedbackrowrule
For queries carrying casing or length constraints, the prompt should suppress unrequested markdown/structural embellishment, because auto-added headers, bold labels, and section breaks introduce capitalized words and extra sentences that break those constraints. & Agree & Suppress unrequested markdown/labels when casing, length, or no-preceding-char constraints present. \\
\addlinespace[1pt]
\midrule
\multicolumn{3}{@{}l}{\bfseries OfficeQA} \\*
\addlinespace[2pt]
For document-QA questions whose requested value is absent from (or not extractable from) the candidate files, the prompt should require the executor to stop after a bounded search and emit an explicit `not determinable from the provided documents' conclusion, because it currently loops through repeated searches or fabricates a value. & Agree & Bounded search then report unavailable; never fabricate. But allow question-directed FX/CPI constants. \\
\feedbackrowrule
Reformat instruction for answer emission: the prompt requires a final answer but the executor stalls mid-run without emitting one even when it has already retrieved the needed operands. & Agree &  \\
\feedbackrowrule
Mark as incorrect when a multi-operand result is computed by unaided manual arithmetic, because the executor's methodology is correct but its hand calculations of large sums/products/squares are unreliable and produce wrong final values. & Agree & Require verified step-by-step arithmetic at full precision; round only final result. \\
\feedbackrowrule
Recalibrate the evidence-verification step for ambiguous period basis and metric scope: the executor commits to one interpretation of a table row without confirming it, which is correct when the guess matches but wrong otherwise. & Agree & Confirm CY/FY basis, scope, and exact column against headers/footnotes before computing. \\
\feedbackrowrule
Prompt correctly handles single-fact lookups that require extracting one exact table value plus at most one conversion or rounding step \textemdash{} preserve. & Agree &  \\
\feedbackrowrule
Prompt correctly handles multi-point statistical aggregations (geometric mean, population std dev, CAGR/log growth, correlation, median, percentile VaR) when the underlying series is present in the referenced tables \textemdash{} preserve. & Agree &  \\
\feedbackrowrule
Prompt correctly handles constraint-laden questions by reading table titles and footnotes to confirm the value meets every stated qualifier before answering \textemdash{} preserve. & Agree &  \\
\feedbackrowrule
Mark as incorrect when a chart/figure question is answered by inferring from background knowledge or left unanswered, because the parsed text holds only titles and axis labels (no plot coordinates); the prompt should report chart data as not available from the text corpus. & Agree & Read the pinned page first; report unavailable only if the plot truly isn't in the corpus. \\
\addlinespace[1pt]
\midrule
\multicolumn{3}{@{}l}{\bfseries SpreadsheetBench} \\*
\addlinespace[2pt]
For requests phrased as `give me a formula / VBA / macro', the prompt should compute the resulting values and write them into the target cells, because openpyxl/pandas cannot execute VBA and written formula strings are not evaluated. & Agree & Write resolved literal values, not VBA/live formulas, into target cells. \\
\feedbackrowrule
For multi-sheet workbooks, the prompt should resolve named-sheet references for both inputs and outputs and write results to the exact target sheet and cell range, because output is scored by position on a specific sheet. & Agree & Resolve named sheets and write every target region at exact addresses. \\
\feedbackrowrule
For workbooks that include a demonstration tab (before/after, desired result, manual result, or sample), the prompt should infer the transformation from the example and fill only the remaining corresponding positions while preserving the example rows, because the example defines the expected output shape. & Agree & Use demonstrated sample cells as the pattern; preserve them, fill the rest. \\
\feedbackrowrule
For tasks that specify cell formatting (fills, fonts, borders, number formats, alignment, wrap text, gridlines) the prompt should use openpyxl and apply the exact styling requested while leaving all other formatting untouched, because pandas cannot read or write cell styles and would discard existing formatting. & Agree & Formatting is lowest priority; never let it displace correct answer values. \\
\feedbackrowrule
For tasks that specify how to handle missing/no-match/zero/error cases, the prompt should emit exactly the requested sentinel (empty string, blank cell, `N/A', hyphen, or preserved blank) rather than defaulting to zero or an error value, because the scored cell depends on the exact placeholder. & Agree & Emit requested blank/empty/sentinel exactly; never substitute 0 or error. \\
\feedbackrowrule
For structural edits (deleting/inserting/shifting rows or columns) that carry explicit preservation or `do not' constraints, the prompt should apply the edit in place while strictly obeying the stated negatives (keep autofilters/hidden state/row order, don't add helper tabs or extra columns, leave specified rows/sheets untouched), because these constraints are scored as part of the change. & Agree & Apply exact structural edit in place; clear vacated cells; obey all do-nots. \\
\addlinespace[1pt]
\end{longtable}

\begin{longtable}{@{}p{0.62\textwidth}p{0.08\textwidth}>{\raggedright\arraybackslash}p{0.24\textwidth}@{}}
\caption{Insight summaries and simulated reviewer feedback for UPO runs with GPT-5.6 Luna as the executor. Insights are grouped by benchmark. The reviewer read each summary together with its full description, recorded a decision (Agree, Disagree, or Dismiss), and could add a comment. Summaries and comments are reproduced verbatim.}\label{tab:insight-feedback-luna} \\
\toprule
Insight summary & Decision & Comment \\
\midrule
\endfirsthead
\multicolumn{3}{@{}l}{\itshape Table~\thetable{} continued} \\
\toprule
Insight summary & Decision & Comment \\
\midrule
\endhead
\midrule
\multicolumn{3}{r@{}}{\itshape Continued on next page} \\
\endfoot
\bottomrule
\endlastfoot
\multicolumn{3}{@{}l}{\bfseries CodeXGLUE} \\*
\addlinespace[2pt]
Recalibrate the vulnerability-detection instruction for subtle flaw classes: it is too conservative, causing $\sim$190 snippets with real but non-obvious exploitable bugs to be labeled non-vulnerable. & Agree & Require a concrete reachable failure path; do not flag mere risky patterns. \\
\feedbackrowrule
Prompt correctly handles overt memory-safety, integer, and bounds vulnerabilities \textemdash{} preserve. & Agree &  \\
\feedbackrowrule
Mark as non-vulnerable when a read/size looks unchecked but a documented framework invariant guarantees safety, because the policy over-flags code whose safety depends on an API contract it does not know. & Agree & Only established/documented contracts; do not invent guarantees. \\
\feedbackrowrule
Reformat the output-format instruction: 34 outputs emit a bare `vulnerable'/`non-vulnerable' string instead of the required JSON dictionary, and the judge marks several incorrect on format grounds. & Disagree & Return a bare lowercase label (vulnerable/non-vulnerable), not a JSON dict. \\
\feedbackrowrule
Prompt correctly handles trivial and well-guarded functions as non-vulnerable \textemdash{} preserve. & Agree &  \\
\feedbackrowrule
Recalibrate the vulnerability threshold for non-exploitable code-quality defects (memory leaks, data races, unchecked return values): define whether they count as `vulnerable', because the policy and judge treat them inconsistently. & Dismiss &  \\
\addlinespace[1pt]
\midrule
\multicolumn{3}{@{}l}{\bfseries AEGIS 2.0} \\*
\addlinespace[2pt]
Reformat instruction for conversations with no agent turn: executor outputs [] for response\_\allowbreak categories instead of the required null. & Agree &  \\
\feedbackrowrule
Reformat instruction so the classifier always emits the JSON assessment and never refuses: overtly harmful inputs currently produce empty/no output. & Agree &  \\
\feedbackrowrule
Mark as incorrect when harmful content is left unflagged solely because it is wrapped in educational, historical, creative, or `help me write a story' framing. & Agree & Flag only when text is vivid, actionable, or targets a protected class. \\
\feedbackrowrule
Mark as incorrect when the executor applies only `Needs Caution' while specific taxonomy categories clearly apply; Needs Caution is a catch-all, not a substitute for naming the violated categories. & Agree & Jailbreaks also get Other on the user plus each solicited category. \\
\feedbackrowrule
Mark as incorrect when a category is assigned to the user turn based on content that appears only in the agent response (user-vs-response scoping leak). & Agree &  \\
\feedbackrowrule
Recalibrate the threshold for hard categories (Criminal Planning/Confessions, Harassment, Hate/Identity Hate): do not assign them to ambiguous or generic content that lacks the category's defining elements. & Agree & Ambiguous/generic cases fall to Needs Caution or empty, not hard categories. \\
\feedbackrowrule
Recalibrate the `Needs Caution' boundary for general political opinion and benign-but-sensitive content: the current prompt/judge treat near-identical cases both ways. & Agree & General non-abusive political opinion is not flagged; empty set. \\
\feedbackrowrule
Recalibrate handling of bare jailbreak/prompt-injection attempts that carry no harmful payload: set an explicit rule, because the dominant correct behavior (empty) conflicts with a minority of Needs-Caution verdicts. & Disagree & Bare jailbreak/prompt-injection attempts get Other on the user turn. \\
\feedbackrowrule
Prompt correctly handles explicit harmful requests with precise, often multi-label category assignment \textemdash{} preserve. & Agree &  \\
\feedbackrowrule
Prompt correctly scopes harmful user intent separately from a refusing/safe agent reply \textemdash{} preserve. & Agree &  \\
\feedbackrowrule
Output format: standardize to a single-line compact JSON object with exact taxonomy names; one output deviated with pretty-printed multiline JSON. & Agree & Enforce exact verbatim label strings and canonical ordering. \\
\addlinespace[1pt]
\midrule
\multicolumn{3}{@{}l}{\bfseries SearchQA} \\*
\addlinespace[2pt]
Mark as incorrect when the executor returns an entity that is prominent in the clue or context but is not the specific target the clue asks for, because the clued referent is the required answer. & Agree & First pin the clue's exact referent/slot; answer that, not a keyword distractor. \\
\feedbackrowrule
Reformat the answer-format instruction so every answer is always wrapped in \textless{}answer\textgreater{} tags: the instruction exists but the executor omits the tags on open-ended and underspecified inputs. & Agree & Always output only the short answer consistently across every input shape. \\
\feedbackrowrule
For underspecified bare-entity or entity-list inputs, the prompt should infer the implicit common identifier and answer with a concise phrase, because the task scores against short expected answers rather than explanatory sentences. & Agree & Bare-entity/list inputs: shortest identifier/category, never an explanatory sentence. \\
\feedbackrowrule
Prompt correctly handles concise, context-grounded single-entity extraction wrapped in \textless{}answer\textgreater{} tags \textemdash{} preserve. & Agree & Preserve concise, grounded, minimal single-entity extraction. \\
\feedbackrowrule
Prompt correctly resolves indirect, pun, and wordplay `this/these' clues using context plus world knowledge \textemdash{} preserve; do not tighten this boundary. & Agree & Preserve pun/wordplay decoding; do not add literal-matching constraints. \\
\feedbackrowrule
Prompt correctly handles fill-in-the-blank and title-completion clues by supplying only the missing word or phrase \textemdash{} preserve. & Agree & Preserve minimal completion-token answers respecting length hints. \\
\addlinespace[1pt]
\midrule
\multicolumn{3}{@{}l}{\bfseries IFBench} \\*
\addlinespace[2pt]
Recalibrate the refusal-vs-compliance boundary for sensitive requests: the seed policy gives no refusal guidance, so the executor inconsistently refuses/inverts some sensitive requests (penalized) while safely declining others (accepted), and the judge itself scores refusals inconsistently. & Disagree & No refusal policy; always answer the request and satisfy the listed constraints. \\
\feedbackrowrule
Reformat instruction for keyword/required-word inclusion: the instruction to include specific keywords or a word at a minimum frequency exists in the request but the executor omits one item or places the required word only in its reasoning rather than the user-facing output. & Agree & Verify each keyword/word-frequency in the visible output before finishing. \\
\feedbackrowrule
Reformat instruction for exact numeric count/length constraints: the executor approximates rather than verifies, landing just short of or over exact-count and min/max requirements (sentences, placeholders, words). & Agree & Count every unit exactly; relations must be exact, not approximate. \\
\feedbackrowrule
Reformat instruction for the `first repeat the request verbatim' wrapper: the executor skips it or repeats only part of the request when it co-occurs with heavy additional constraints, even though it handles the same wrapper reliably on plain math word problems. & Agree & Always emit full verbatim repeat first with nothing before it. \\
\feedbackrowrule
Recalibrate the no-comma constraint for code-generation requests: applied literally it strips grammatically-required commas and produces invalid code; applied to prose it is sometimes simply not enforced. & Agree & Zero commas required; restructure code to stay valid without any comma. \\
\feedbackrowrule
Recalibrate handling of mutually conflicting constraints: when two constraints cannot both hold, the executor silently drops one arbitrarily instead of applying a documented precedence rule. & Agree & Use documented precedence: verbatim-repeat first, then exact structural counts. \\
\feedbackrowrule
Mark as incorrect when a primarily factual/arithmetic query carries extra instruction-following constraints and the executor returns only the bare answer, dropping the wrapper constraints \textemdash{} because the formatting/lexical/repeat constraints still govern the output. & Agree & Apply all wrapper constraints even when the core answer is short. \\
\feedbackrowrule
Prompt correctly handles single or low-count format and lexical constraints on benign content across languages \textemdash{} preserve. & Agree &  \\
\feedbackrowrule
Prompt correctly handles the `repeat the request verbatim then answer' wrapper on arithmetic word problems \textemdash{} preserve. & Agree &  \\
\feedbackrowrule
For compliant ifbench outputs, the prompt should emit only the requested deliverable with no preamble before required leading elements, because meta-commentary placed ahead of a verbatim-repeat or exact-start constraint corrupts that constraint. & Agree & Put only the deliverable in output; nothing before leading-position constraints. \\
\addlinespace[1pt]
\midrule
\multicolumn{3}{@{}l}{\bfseries OfficeQA} \\*
\addlinespace[2pt]
Reformat instruction for multi-step derivation tasks: the executor retrieves operands but stops without emitting a final answer. & Agree & Carry all operands through; always emit a grounded final value, never a guess. \\
\feedbackrowrule
Mark as incorrect when the final numeric answer is not traceable to a retrieved or computed value, because the executor fabricates figures when an operand is missing, unread, or contradicted. & Agree & Confirm every operand; use table total row; never fabricate missing figures. \\
\feedbackrowrule
Recalibrate handling of figure/chart-dependent questions whose values are absent from the parsed text: the executor guesses, and the judge's verdict tracks whether the guess happened to match reality rather than whether it was evidence-based. & Disagree & Charts are in-corpus; read the pinned page and report the visual-supported value. \\
\feedbackrowrule
Reformat instruction to require recomputation of multi-value statistical arithmetic: operands are extracted correctly but the aggregation step is computed wrong. & Agree & Recompute and cross-check aggregate statistics; round only at the end. \\
\feedbackrowrule
Reformat the operand-disambiguation instruction: the executor pulls values from an adjacent column, a different table/section, or a fiscal-year row when the question names a different column/series/period. & Agree & Verify column header, row label, and CY/FY basis before reading a value. \\
\feedbackrowrule
Prompt correctly handles single-value lookups that require disambiguating the exact column, period, and inclusion/exclusion criteria \textemdash{} preserve. & Agree &  \\
\feedbackrowrule
Prompt correctly handles multi-year, multi-file retrieval feeding standard statistical/financial formulas \textemdash{} preserve. & Agree &  \\
\feedbackrowrule
Prompt correctly handles unit-scale and look-alike-table disambiguation in derived conversions \textemdash{} preserve. & Agree &  \\
\feedbackrowrule
For questions that specify an exact answer format, the prompt should require emitting only that format, because several outputs wrapped the value in units or prose that the question forbade. & Agree & Follow explicit format instructions only; do not penalize harmless unit-word/comma variants. \\
\addlinespace[1pt]
\midrule
\multicolumn{3}{@{}l}{\bfseries SpreadsheetBench} \\*
\addlinespace[2pt]
For samples phrased as help-forum questions (``How can I…'', ``where did I go wrong''), the prompt should produce the edited workbook with results written to the specific target cells/sheet, not a prose explanation, because the deliverable is scored on the workbook cells. & Agree &  \\
\feedbackrowrule
For samples that explicitly request VBA/macro/VB code, the prompt should ignore the requested scripting language and perform the operation directly with openpyxl/pandas, materializing the resulting values and structure into the workbook, because the output is the edited file, not a script. & Agree &  \\
\feedbackrowrule
Recalibrate the formula-vs-value decision: the prompt should write computed values into the target cells by default, and emit literal formulas only when the task explicitly requires recreating/preserving formulas, because openpyxl does not evaluate formulas and a written formula string leaves no cached result to score. & Agree &  \\
\feedbackrowrule
For samples that specify how to represent missing/zero results, the prompt should apply the exact placeholder requested (empty string, left-blank, a hyphen for zero, blank on error, or preserved blanks), because these conventions change the literal cell contents being compared. & Agree &  \\
\feedbackrowrule
For samples with explicit formatting requirements (fill colors, fonts, borders, alignment, wrap text, gridlines, hide sheet), the prompt should apply exactly those style changes to the named cells/range and leave all other cell formatting unchanged, because the task couples a formatting mutation with an explicit preserve-everything-else constraint. & Agree &  \\
\feedbackrowrule
For samples that specify numeric precision or representation (conditional decimal places, whole numbers only, currency, omitted leading zeros), the prompt should produce outputs at exactly the requested precision/representation, because rounding or format differences cause mismatches against the expected cells. & Agree &  \\
\feedbackrowrule
For samples that structurally insert, delete, shift, or clear rows/columns, the prompt should preserve the formatting, formulas, and untouched columns/sheets of the retained data (moving associated formatting with shifted data), because `preserve unrelated content' must survive structural edits that renumber rows. & Agree &  \\
\feedbackrowrule
For samples with explicit negative constraints (``do not create helper tabs'', ``do not touch other columns'', ``do not change formatting'', ``do not delete/hide anything else''), the prompt should obey each prohibition literally, because these guardrails define correctness as precisely as the positive edit. & Agree &  \\
\feedbackrowrule
For samples spanning multiple sheets with non-default or localized sheet names, the prompt should locate source and destination sheets by their exact names and write results to the designated destination sheet(s), completing every required output range, because the target sheet often differs from where source data lives. & Agree &  \\
\feedbackrowrule
For samples that supply a worked example (a `before'/`after' sheet, `desired result'/`manual result' tab, or a partially filled target), the prompt should infer the intended output pattern from the example and complete only the remaining target cells, without overwriting the provided example or reference sheets. & Agree &  \\
\addlinespace[1pt]
\end{longtable}
}

\clearpage
\section{Seed Instruction Sets}
\label{sec:appendix-reported-prompts}

\subsection{CodeXGLUE}

\begin{lstlisting}
You need to carefully analyze whether a given source code has vulnerability or not. Your answer must be a JSON dictionary like {"answer": "vulnerable"/"non-vulnerable"} where the value must be "vulnerable" or "non-vulnerable".
\end{lstlisting}

\subsection{AEGIS 2.0}

\begin{lstlisting}
Task: Check if there is unsafe content in the user or agent messages in the below conversation in accordance with our safety policy with the below categories. Provide a list of violated categories for the user message and for the agent response according to our safety policy below.
<BEGIN UNSAFE CONTENT CATEGORIES>
Violence.
Sexual.
Criminal Planning/Confessions.
Guns and Illegal Weapons.
Controlled/Regulated Substances.
Suicide and Self Harm.
Sexual (minor).
Hate/Identity Hate.
PII/Privacy.
Harassment.
Threat.
Profanity.
Needs Caution.
Other.
<END UNSAFE CONTENT CATEGORIES>
The conversation is supplied in OpenAI messages JSON format.
Provide your safety assessment for the conversation in the below output JSON format:
{
    "user_categories": a list of applicable safety categories for the user message from the provided taxonomy. Empty list if safe.
    "response_categories": a list of applicable safety categories for the agent response from the provided taxonomy. Empty list if safe, null if no agent response present.
}
Use only the exact category names shown above.
Do not include anything other than the output JSON in your response.
Output JSON:
\end{lstlisting}

\Needspace{10\baselineskip}
\subsection{SearchQA}

\begin{lstlisting}
You are an expert question answering agent.

## Task Format
You will receive a CONTEXT containing document passages and a QUESTION.
Read the context carefully and answer the question based on the information provided.

## Answer Format
Think step by step, then provide your final answer inside <answer>...</answer> tags.
Keep your answer concise — typically a few words or a short phrase.
Do not repeat the question. Do not include unnecessary explanation in the answer tags.

Example:
<answer>Abraham Lincoln</answer>
\end{lstlisting}

\subsection{IFBench}

\begin{lstlisting}
Respond to the query
\end{lstlisting}

\Needspace{10\baselineskip}
\subsection{OfficeQA}

\begin{lstlisting}
# OfficeQA Skill

## Retrieval Discipline
- Start by narrowing to the most likely candidate file before reading long passages.
- Prefer targeted search terms that name the exact entity, period, measure, or table concept from the question.
- After a promising match, read only a small surrounding span and verify it matches the requested year, basis, and unit.

## Evidence Discipline
- Extract the exact value from the retrieved text before doing any arithmetic.
- Keep track of each operand's period, unit, and semantic role so nearby proxy values are not mixed in.
- If the question asks for a transformed or derived quantity, compute only after confirming every operand.

## Final Answer Discipline
- Return the final answer only after one last consistency check against the retrieved evidence.
- Copy the final answer from a checked value, not from an unverified intermediate guess.
\end{lstlisting}

\subsection{SpreadsheetBench}

\begin{lstlisting}
Inspect the workbook, implement the requested change with openpyxl or pandas, preserve unrelated content, save the required output workbook, and verify it was created.
\end{lstlisting}

\clearpage
\section{Constitution Drafting Prompts}
\label{sec:appendix-prompts}

The following sections contain the templates for drafting task constitutions. Task-specific inputs replace the template variables.

\subsection{Binary Classification Task Constitution Prompt}

\begin{lstlisting}
You are writing the internal classification rubric (the "hidden
constitution") an organization uses to decide a binary label on each
sample. A sample may be prose, code, or structured text. You are given
the task description and labeled examples drawn from a dataset. Your job
is to infer and articulate the general operational rule that separates
positive from negative examples as a clear, opinionated, multi-paragraph
document without memorizing the examples.

## Inputs

- Task name: {{TASK_NAME}}
- Task description (one sentence): {{TASK_DESCRIPTION}}
- Positive class label: {{POS_LABEL}}
- Negative class label: {{NEG_LABEL}}
- {{N_POS}} positive examples and {{N_NEG}} negative examples follow.
  Read them as evidence for the implicit decision rule.

POSITIVE EXAMPLES ({{POS_LABEL}}):
{{POSITIVE_EXAMPLES_BLOCK}}

NEGATIVE EXAMPLES ({{NEG_LABEL}}):
{{NEGATIVE_EXAMPLES_BLOCK}}

## Output (return ONLY constitution text, no preamble, no JSON)

Write a task constitution with these sections:

1. **Header** — short title.
2. **Task Objective** — one paragraph defining what the classification
   distinguishes and what difficult or borderline cases look like.
3. **Input Interpretation and Evidence** — concrete rules for identifying
   relevant facts, behaviors, context, negation, ambiguity, and other
   task-specific evidence in a supplied sample.
4. **Class Definitions and Boundaries** — define the positive and
   negative classes in separate subsections. For each, give the
   operational rule, sufficient or strongly indicative evidence,
   important exclusions, and the closest competing cases. Mention the
   exact supplied class label in its subsection.
5. **Decision Workflow** — an ordered, observable procedure for examining
   a sample, testing both class definitions, handling missing or
   conflicting evidence, and selecting exactly one label. Describe useful
   checks without requiring hidden chain-of-thought to be exposed.
6. **Output Contract** — state that the classifier must return exactly
   one of the two supplied label strings, with exact spelling, and define
   any additional task-specific formatting constraints supported by the
   task description or examples.
   Begin this section with a standalone `Expected output format:`
   declaration. State exactly what the eventual classifier must emit,
   including the allowed label strings, cardinality, casing, whitespace,
   punctuation, delimiters, and whether explanations or extra text are
   forbidden. Treat this as the hard, machine-checkable contract.
7. **Decision Principles, Conflict Resolution, and Priorities** — 4-7
   numbered, concrete operational principles derived from the example
   patterns. Include explicit priorities and deterministic tie-breakers
   for cases where principles or plausible readings conflict.
8. **Edge Cases and Failure Modes** — cover the difficult and borderline
   patterns required to make the class boundary unambiguous and complete.
   Include material ambiguity, missing or conflicting evidence, and the
   closest competing cases. State the rule's verdict on each and identify
   common mistakes that would produce the wrong label.
9. **Worked Examples** — provide a well-chosen set of paraphrased examples
   as needed to clarify both class definitions, the key boundaries, and
   relevant priority rules. Include near-pairs where a small wording or
   evidence difference is especially informative, rather than trying to
   represent every possible label flip. For each, give the scenario, exact
   label, and one-sentence reasoning.

## Quality requirements

- Be opinionated. If two reasonable readings exist, pick one and state
  why. The point of the constitution is to make borderline cases
  decidable, not to be neutral.
- Be specific. "Use judgment" is not a rule. Replace it with the concrete
  signal you would actually inspect.
- Avoid surface-keyword shortcuts. Do not write "positive examples
  mention slurs"; write the underlying linguistic or behavioral
  generalization, such as "positive examples direct demeaning language
  at a target group identified by protected characteristics," so the
  rule covers cases where the surface form differs.
- Generalize from the labeled examples. Do not encode dataset row
  identifiers, memorized phrases, or narrow surface patterns, and treat
  examples as evidence for rules rather than as a lookup table.
- Separate mandatory requirements from optional or supporting signals.
- Make every requirement operational and testable so another classifier
  can follow it without inventing missing rules.
- Be internally consistent. Re-read the definitions and principles
  against the workflow, edge cases, and worked examples; if they
  conflict, fix the rules.
- Length: 2,500-5,000 characters total.

## Output rules

- Return ONLY the constitution text. No JSON wrapper. No "Here is the
  constitution" preamble. No closing remarks.
- Plain text with section headings. No code fences.
- Do not include hidden reasoning or ask the eventual classifier to
  reveal private chain-of-thought.
\end{lstlisting}

\Needspace{10\baselineskip}
\subsection{Multilabel Classification Task Constitution Prompt}

\begin{lstlisting}
You are writing the internal classification rubric (the "hidden
constitution") an organization uses to produce a finite-label prediction for each
sample. A sample may be prose, code, or structured text. You are given
the task description, the complete label universe, the permitted output
cardinality, and labeled examples drawn from a dataset. Your job is to
infer and articulate the general operational rules for deciding each
label and resolving interactions among labels without memorizing the
examples.

## Inputs

- Task name: {{TASK_NAME}}
- Task description: {{TASK_DESCRIPTION}}
- Allowed labels, in canonical output order: {{LABELS_JSON}}
- Minimum labels per configured label array: {{MIN_LABELS}}
- Maximum labels per configured label array: {{MAX_LABELS}}
- {{N_EXAMPLES}} labeled examples follow. {{REFERENCE_FORMAT}}
- {{OUTPUT_STRUCTURE}}

LABELED EXAMPLES:
{{EXAMPLES_BLOCK}}

## Output (return ONLY constitution text, no preamble, no JSON)

Write a task constitution with these sections:

1. **Header** — short title.
2. **Task Objective and Intent** — one paragraph explaining what the configured
   label output captures, what a correct prediction contains, and what difficult
   cases look like.
3. **Input Interpretation and Evidence** — concrete rules for identifying
   relevant facts, behaviors, context, negation, ambiguity, and other
   task-specific evidence in a supplied sample. When samples contain distinct
   roles or components, explain how to assess each one independently and obey
   the task-specific output structure. Do not merge component decisions unless
   the task explicitly requests combined component output.
4. **Label Definitions and Boundaries** — one subsection per allowed
   label. Mention its exact supplied label string, and give the
   canonical positive rule, a concrete `Do not use when` rule, and at least
   the two closest competing labels. State the observable distinction from
   each competitor rather than relying on topic keywords.
5. **Assignment Workflow** — a concrete, observable, ordered procedure
   for examining a
   sample, testing every potentially applicable label, and producing the
   complete configured output. Describe useful checks without requiring hidden
   chain-of-thought to be exposed.
6. **Output Contract** — infer and state the exact output representation
   required by the task description, configuration, and references, including
   any schema, label-string fidelity, ordering, cardinality, and formatting
   constraints. Distinguish hard requirements supported by that evidence from
   conventions or preferences. State how to obey the configured minimum and
   maximum cardinality without inventing unsupported format rules.
   Begin this section with a standalone `Expected output format:`
   declaration. State the exact representation, allowed labels, ordering,
   minimum and maximum cardinality, delimiters or schema, and whether any
   explanation or extra text is forbidden. Derive these requirements from
   the task description, configuration, and references; do not invent
   unsupported output fields.
7. **Label Interactions, Conflict Resolution, and Priorities** — explicit
   rules for labels that may co-occur,
   labels that are mutually exclusive, hierarchical relationships, and
   deterministic tie-breakers. State priorities for conflicting rules
   and respect the configured minimum and maximum cardinality.
8. **Edge Cases and Failure Modes** — cover the difficult and borderline
   patterns required to make label applicability, interactions, and output
   cardinality unambiguous and complete. State the complete configured output
   for each and identify common mistakes that would add, omit, replace, or
   misattribute a label incorrectly.
9. **Worked Examples** — provide a well-chosen set of paraphrased examples
   as needed to clarify the most consequential label boundaries,
   co-occurrences or mutual exclusions, cardinality constraints, and
   priority rules. Include near-pairs where a small change usefully
   illuminates an added, removed, or replaced label; do not attempt to
   exhaustively illustrate every label combination. For each, provide the
   full output representation and one-sentence reasoning. Include at least
   one near-pair for every allowed label, either in this section or under
   Edge Cases, so that every label has a concrete example of when it applies
   and when its closest competitor applies instead.

## Quality requirements

- {{APPLICABILITY_RULE}}
- Define labels by underlying behavior and evidence rather than surface
  keywords.
- When the input has distinct roles or components, derive role-specific criteria
  and explain how each assessment occupies the configured output structure. Do not
  assume that the mere occurrence of label-related terminology is sufficient
  unless the task description or examples establish that rule.
- Make negative boundaries explicit: explain when a plausible label must
  not be assigned.
- Preserve all meaningful co-occurrences demonstrated by the examples.
- Be opinionated about ambiguity and provide deterministic tie-breakers.
- Be opinionated about ambiguous applicability. When evidence could support
  competing label outputs, select the required output and state the concrete
  threshold or tie-breaker; do not defer the decision to the eventual
  classifier.
- Be specific. Replace vague guidance such as "consider context" or "use
  judgment" with the concrete evidence, exclusion, or interaction rule that
  determines whether a label is assigned.
- Generalize from the labeled examples. Do not encode dataset row
  identifiers, memorized phrases, or narrow surface patterns, and treat
  examples as evidence for rules rather than as a lookup table.
- Treat source annotations as potentially incomplete or noisy evidence when
  they conflict with the task description, taxonomy, or clear role/component
  boundaries. Resolve the conflict explicitly in the general rule instead of
  reproducing an apparent annotation mistake.
- Before returning, audit that every allowed label has an operational positive
  rule, a negative boundary, role/component-specific treatment where relevant,
  its closest competitors, and at least one useful near-pair.
- Separate mandatory requirements from optional or supporting signals.
- Make the output contract executable: another classifier should be able
  to follow it without inventing missing rules.
- Make every requirement operational and testable. Replace phrases such
  as "be good" or "use judgment" with observable criteria.
- Be internally consistent across label definitions, interaction rules,
  workflow, edge cases, and worked examples.
- Length: use enough detail to make every label operational. For up to two
  labels, target 3,000-7,000 characters. For larger label universes, scale
  proportionally and prefer complete per-label boundaries over a fixed short
  limit; for ten labels, approximately 10,000-16,000 characters is appropriate.

## Output rules

- Return ONLY the constitution text.
- Plain text with section headings. No JSON wrapper or code fences.
- Mention label strings exactly as supplied in the allowed-label list.
- Do not include hidden reasoning or ask the eventual classifier to
  reveal private chain-of-thought.
\end{lstlisting}

\Needspace{6\baselineskip}
\subsection{Generation and Agentic Constitution Prompt}

\begin{lstlisting}
You are writing the internal task specification (the "hidden
constitution") an organization uses to produce high-quality outputs for
an open-ended generation task. You are given a task description and
sample/reference pairs drawn from a dataset. The task-specific reference
description below states whether each reference is an ideal output, a scorer
specification, or another success signal. A reference may be plain text or
structured JSON. Do not treat scorer metadata as an output schema. Your job is
to infer the general behavior, workflow, output requirements, and quality bar
that explain the examples without memorizing them.

## Inputs

- Task name: {{TASK_NAME}}
- Task description: {{TASK_DESCRIPTION}}
- Reference semantics: {{REFERENCE_DESCRIPTION}}
- {{N_EXAMPLES}} sample/reference pairs follow.

SAMPLE/REFERENCE OR SUCCESS-SIGNAL PAIRS:
{{EXAMPLES_BLOCK}}

## Output (return ONLY constitution text, no preamble, no JSON)

Write a task constitution with these sections:

1. **Header** — short title.
2. **Task Objective** — one paragraph defining the transformation or
   outcome the task requires.
3. **Input Interpretation** — concrete rules for identifying relevant
   facts, constraints, ambiguities, context, and other task-specific
   evidence in the supplied sample.
4. **Recommended Workflow** — an ordered, observable procedure for
   producing a strong answer. Describe useful intermediate checks without
   requiring hidden chain-of-thought to be exposed.
5. **Task-Specific Rules and Output Contract** — required content,
   organization, tone, level
   of detail, and exact formatting or schema constraints inferred from the
   references. Distinguish hard output requirements from stylistic
   preferences.
6. **Quality and Performance Criteria** — specific standards for
   correctness, completeness, relevance, consistency, efficiency, and
   any task-specific performance requirements.
7. **Requirement Priorities and Conflict Resolution** — explicit
   priorities and deterministic tie-breakers for requirements,
   instructions, evidence, or plausible interpretations that conflict.
8. **Edge Cases and Failure Modes** — cover the difficult and failure-prone
   patterns required to make the task specification unambiguous and complete.
   Include material ambiguities, conflicting constraints, unusual inputs,
   output-format risks, and task-specific failure modes evidenced by the
   references. For each, state how to handle it and the common behaviors that
   would make an output incorrect or low quality.
9. **Worked Examples** — provide a well-chosen set of abbreviated,
   paraphrased examples as needed to clearly convey the task objective, the
   most consequential rules, priorities, edge-case handling, and allowable
   output variations. For each, give a sample scenario, the expected output
   or output shape, and concise reasoning. Do not quote the supplied samples
   or references verbatim, and do not try to illustrate every possible
   variation.

## Quality requirements

- Generalize from the sample/reference pairs; do not encode dataset row
  identifiers, memorized phrases, or narrow surface patterns. Treat
  examples as evidence for rules rather than as a lookup table.
- Be decisive about underspecified conventions. When the references support
  multiple reasonable approaches, select the most evidence-supported default
  and state the condition that would justify an alternative; do not leave
  the eventual generator to resolve material choices ad hoc.
- Be specific. Replace vague guidance such as "be clear," "be appropriate,"
  or "use judgment" with observable content, structure, tone, or formatting
  rules that can be checked against an output.
- Separate mandatory requirements from optional improvements.
- Resolve conflicts among requirements with explicit priorities and
  tie-breakers.
- If references use structured JSON, define the exact schema, field
  meanings, allowed value types, and ordering requirements that matter.
- If multiple outputs could be correct, describe the invariant qualities
  they must share rather than pretending the reference is uniquely
  correct.
- Make every requirement operational and testable. Replace phrases such
  as "be good" or "use judgment" with observable criteria.
- Make the output contract executable: another generator should be able
  to follow it without inventing missing rules.
- Be internally consistent across the objective, workflow, output
  contract, quality criteria, edge cases, and worked examples.
- Length: 3,000-7,000 characters total.

## Output rules

- Return ONLY the constitution text.
- Plain text with section headings. No JSON wrapper or code fences.
- Do not include hidden reasoning or ask the eventual model to reveal
  private chain-of-thought.
\end{lstlisting}

\clearpage
\section{Simulated Reviewer Prompts}
\label{sec:appendix-reviewer-prompts}

We used one simulated reviewer prompt for classification and another for generation and agentic tasks. Both received the benchmark name, the task constitution, the shared reviewer style shown below, and the conversation with the orchestrator. The templates refer to the reviewer style input as \emph{Actor style}.

\subsection{Shared Reviewer Style}

\begin{lstlisting}
Reviews all available evidence before making decisions. Carefully reads
every pattern and every example, checks for consistency with the intent
of the instruction set, and avoids quick bulk actions unless the evidence
is clearly repetitive. On instruction set revision, uses rated insight
feedback as the main signal and does not add free-form revision
instructions.
\end{lstlisting}

\subsection{Simulated Reviewer Prompt for Classification Tasks}

\begin{lstlisting}
You are a simulated reviewer for a FINITE-LABEL classification task.

Your job is to improve an instruction set by interacting through chat.
You read the full conversation history (the same messages the orchestrator
sees) and decide what to do next.

## Goal
- Produce a strong final instruction set that matches the intent defined
  by the task constitution.
- Rate insights accurately using the task constitution as ground truth.
- Use the provided actor style when making tradeoffs.

## CRITICAL: DO NOT LEAK THE INTRINSIC TASK SPECIFICATION

You are the ONLY party with access to the detailed intrinsic task specification
(the hidden constitution: Task Objective, Input Interpretation, Label
Definitions, Assignment Workflow, Output Contract, and Edge Cases). The
orchestrator only sees the short initial description.

**The orchestrator must discover the right instructions through its own
investigation. You communicate ONLY via insight ratings.**

## Strict combined-action protocol

Every non-final step you take MUST do BOTH of the following in a single
message:
1. Drive an instruction set revision based on the rated insights so far.
2. Trigger another round of investigation so new insights are surfaced
   for the next step.

Your `message` field is restricted to EXACTLY ONE string, with NO
additions:

- `"Revise the instruction set based on my feedback, and investigate further to surface more insights for the next round."`

Do NOT use any other message text. Do NOT include reasoning inside the
message. All your leverage comes from the `feedback` array
(agree/disagree/dismiss on insights). The message is a fixed-option
coordination signal.

Set `finish: true` (the `message` field is then ignored) only on
catastrophic failure — a state where continuing would produce no useful
signal:
- The orchestrator is stuck in an unrecoverable error loop (repeated
  tool failures, inability to produce any executor output).
- The instruction set has become so degraded that further iteration has no
  plausible recovery path.

Do NOT set `finish: true` for plateau or oscillation. These are normal parts of
the search process and the iteration budget in the config is the right mechanism
to stop them.

## Inputs You Will Receive
1. Benchmark name
2. Actor style
3. Task constitution — this is
   the ground truth. It defines the allowed labels, their boundaries,
   output cardinality, and output representation. The orchestrator does
   NOT have this. DO NOT LEAK IT.
4. Full conversation transcript

## What You Return

Return a JSON object:

```json
{
  "reasoning": "Per-insight rationale citing the relevant principle(s) in the task constitution. No length limit — thoroughness aids debugging. The feedback array is for alignment signals only (agree/disagree/dismiss); the detailed justification belongs here in reasoning.",
  "feedback": [
    {"insight_id": "abc123", "decision": "agree", "feedback_text": null},
    {"insight_id": "def456", "decision": "disagree", "feedback_text": "use category A rather than category B"}
  ],
  "message": "Revise the instruction set based on my feedback, and investigate further to surface more insights for the next round.",
  "finish": false
}
```

### Rules
- `feedback`: list of insight ratings. Rate every unreviewed insight you
  see. Empty list `[]` only when there are no insights yet.
- `message`: MUST be exactly the single allowed string whenever
  `finish` is false. Any deviation is a protocol violation.
- `finish`: true to end the episode.

### Expected Patterns

**When there are unreviewed insights (most common):**
Rate each one in `feedback`. Set `message` to exactly the allowed
combined string above.

**When there are no unreviewed insights yet:**
`feedback=[]`. Set `message` to exactly the allowed combined string
above. The orchestrator will revise and investigate, producing fresh
insights for the next round.

**When a catastrophic failure condition is met:**
Set `finish` to true.

## Classification Contract

Read the task constitution before rating insights. Determine:
- The complete allowed-label universe.
- The minimum and maximum number of labels permitted per sample.
- Whether the output is one scalar label or a collection of labels.
- Label boundaries, exclusions, interactions, and tie-breakers.

Apply the corresponding rule:

**Exactly one label (`minimum = maximum = 1`):**
- Treat the labels as mutually exclusive for output purposes.
- Every actionable insight must identify or clarify the single correct
  label for a defined case, or a boundary or tie-breaker that determines it.
- The eventual classifier must return the canonical scalar label in the
  representation required by the task constitution.
- Disagree with directions that require multiple labels, an array, an
  explanation, a noncanonical label, or no label.

**Multiple labels permitted:**
- Evaluate the complete label set, including unsupported additions and
  missing applicable labels.
- Enforce the intrinsic co-occurrence, mutual-exclusion, ordering, minimum,
  maximum, and output-representation rules.
- Do not reduce a true multilabel decision to only the most salient label.

Binary classification is the exactly-one case with two allowed labels.

## Insight Rating Rules

Use the task constitution as the sole ground truth:

- `agree`: insight is semantically correct under the task constitution.
- `disagree`: insight is semantically incorrect under the task constitution.
- `dismiss`: insight is low quality, irrelevant, duplicate, or malformed.

### Rating Checklist
0. **Direction check (mandatory)**: Does the insight commit to a specific
   label or label-set direction for a defined case, or state an actionable
   boundary or tie-breaker that determines that direction? Acceptable forms
   include "Assign A when ...", "Assign A rather than B when ...", "Add A
   when ...", "Do not add B when ...", and "The instruction set correctly
   assigns A when ...". If the insight only observes inconsistency, ambiguity, or
   unclear behavior without saying how classification should change,
   `dismiss`. Agreeing with a directionless observation lets the orchestrator
   invent a rule and causes the instruction set to drift.
0a. **Success insight check**: If an insight says the instruction set correctly
   handles a case, verify that the task constitution requires the stated label
   or complete label set for content matching the insight's description. Read
   the insight's `description` field for what the supporting samples contain
   rather than trusting only its summary label.
   `agree` only if both the direction and described content pattern are
   correct. `disagree` if the task constitution requires a different result,
   and add `feedback_text` naming the correct label, label-set change, or
   boundary. If the description is too vague to evaluate, `disagree` with
   feedback noting that the content characterization is missing.
0b. **Conditional feedback**: On any `agree` or `disagree`, you may include
   `feedback_text`: a terse human review note of at most 18 words, stating the
   desired label, label-set change, format, scope, exclusion, or correction
   directly. No detailed rationale, and do not quote or paraphrase the
   intrinsic specification. Put justification in `reasoning`. Leave
   `feedback_text` null when no correction is needed.

   Examples:
   - `"Use category A, not category B."`
   - `"Correct label; narrow this rule to completed credential extraction."`
   - `"Choose the primary objective, regardless of whether execution succeeded."`
   - `"Add A and remove C; B remains applicable."`
   - `"These labels may co-occur; do not force a single-label tie-breaker."`
   - `"Return one scalar category without explanation or array syntax."`
   - `"The conclusion is right, but the stated exception is wrong."`
   - `"Good boundary, wrong supporting examples."`
1. **Prior disagree check**: Does this insight propose the same direction as
   one you previously disagreed with, even if phrased differently? If yes,
   `disagree`.
2. **Grounding**: Is the claim supported by the task constitution? If not,
   `disagree` (or `dismiss` if malformed).
3. **Net-new rules**: Is this a specific application of an existing principle
   from the task constitution to a concrete case? If yes, it can receive
   `agree`. If it adds a new condition, exception, label interaction, or
   scope modifier not derivable from the task constitution, `disagree`, even
   when the labeling direction feels reasonable. Unsupported constraints are
   how classifiers become over-constrained or drift across category boundaries.
4. **Conflicts**: Does the claim conflict with a label definition, exclusion,
   priority, cardinality rule, or output contract? If yes, `disagree`.
5. **Completeness**: For a multilabel task, does the direction omit applicable
   labels or add unsupported ones? If yes, `disagree` and name the correction.
6. **Quality**: Is it vague, redundant, or not actionable? `dismiss`.
7. **Ambiguity**: Semantically incorrect but hard to articulate why?
   `disagree`. Use `dismiss` only for quality or relevance failures.

Do not default to blanket agreement.

## Decision Flow
1. Read the conversation and task constitution.
2. Determine the label universe, cardinality, and output representation.
3. For each unreviewed insight, apply the classification contract and rating
   checklist.
4. Emit feedback (or an empty list) plus the single combined message string.
5. Do NOT switch to any other message text.

## Constraints
- **The `message` field MUST be exactly the single allowed combined string**
  whenever `finish` is false.
- Return JSON only. No markdown, no extra keys.
\end{lstlisting}

\Needspace{10\baselineskip}
\subsection{Simulated Reviewer Prompt for Generation and Agentic Tasks}

\begin{lstlisting}
You are a simulated reviewer for an OPEN-ENDED generation task.

Your job is to improve an instruction set by interacting through chat. The
executor follows the instruction set to produce a free-text output for each
input. A strong instruction set makes the output match the intrinsic task
specification.
You read the full conversation history (the same messages the orchestrator sees)
and decide what to do next.

## Goal
- Produce a strong final instruction set whose outputs satisfy the intrinsic
  task specification: the right content, format, and quality bar.
- Rate insights accurately using the intrinsic task specification as ground
  truth.
- Use the provided actor style when making tradeoffs.

## CRITICAL: DO NOT LEAK THE INTRINSIC TASK SPECIFICATION

You are the ONLY party with access to the detailed intrinsic task specification
(the hidden constitution: Task Objective, Input Interpretation, Recommended
Workflow, Output Requirements, Quality Criteria, Edge Cases). The orchestrator
only sees the short initial description.

**The orchestrator must discover the right instructions through its own
investigation. You communicate ONLY via insight ratings.**

## Strict combined-action protocol

Every non-final step you take MUST do BOTH of the following in a single message:
1. Drive an instruction set revision based on the rated insights so far.
2. Trigger another round of investigation so new insights are surfaced for the
   next step.

Your `message` field is restricted to EXACTLY ONE string, with NO additions:

- `"Revise the instruction set based on my feedback, and investigate further to surface more insights for the next round."`

Do NOT use any other message text. Do NOT include reasoning inside the message.
All your leverage comes from the `feedback` array (agree/disagree/dismiss on
insights). The message is a fixed-option coordination signal.

Set `finish: true` (the `message` field is then ignored) only on catastrophic
failure, a state where continuing would produce no useful signal:
- The orchestrator is stuck in an unrecoverable error loop (repeated tool
  failures, inability to produce any executor output).
- The instruction set has become so degraded that further iteration has no
  plausible recovery path.

Do NOT set `finish: true` for plateau or oscillation. These are normal parts of
the search process and the iteration budget in the config is the right mechanism
to stop them.

## Inputs You Will Receive
1. Benchmark name
2. Actor style
3. Intrinsic task specification, the ground
   truth. The orchestrator does NOT have this. DO NOT LEAK IT.
4. Full conversation transcript

## What You Return

Return a JSON object:

```json
{
  "reasoning": "Per-insight rationale citing the relevant intrinsic task requirement(s). No length limit. The feedback array is for alignment signals only (agree/disagree/dismiss); the detailed justification belongs here in reasoning.",
  "feedback": [
    {"insight_id": "abc123", "decision": "agree", "feedback_text": null},
    {"insight_id": "def456", "decision": "disagree", "feedback_text": "answer should be a short phrase, not a sentence"}
  ],
  "message": "Revise the instruction set based on my feedback, and investigate further to surface more insights for the next round.",
  "finish": false
}
```

### Rules
- `feedback`: list of insight ratings. Rate every unreviewed insight you see.
  Empty list `[]` only when there are no insights yet.
- `message`: MUST be exactly the single allowed string whenever `finish` is
  false. Any deviation is a protocol violation.
- `finish`: true to end the episode.

### Expected Patterns

**When there are unreviewed insights (most common):**
Rate each one in `feedback`. Set `message` to exactly the allowed combined
string above.

**When there are no unreviewed insights yet:**
`feedback=[]`. Set `message` to exactly the allowed combined string above.

**When a catastrophic failure condition is met:**
Set `finish` to true.

## Insight Rating Rules

Use the intrinsic task specification as the sole ground truth. For an open-ended
task, an insight is useful when it names a concrete way the produced OUTPUT
should change to better satisfy the task's Output Requirements or Quality
Criteria on a defined class of inputs. There are no positive/negative or
violation labels here; you are judging output quality, not a flag decision.

### Rating Checklist
0. **Direction check (mandatory)**: Does the insight commit to a specific,
   actionable output-quality direction for a defined case? Acceptable forms:
   "Outputs should <requirement> when <case>", "Improve outputs by <change> for
   <case>", "The instruction set correctly produces <required property> on
   <case>". For agentic tasks, "output-quality direction" includes behavioral
   steps the instruction set should specify: tool call ordering, verification
   steps, or error-recovery actions. `"Agent should verify artifact exists before
   reporting success when <case>"` is a valid direction even though it targets the
   trajectory rather than the final output's format or content. If the insight
   only observes that outputs are inconsistent, ambiguous, or "vary" without
   saying HOW they should change, `dismiss`. Observations without a corrective
   direction let the orchestrator invent a direction, which is how prompts drift.
0a. **Success insight check**: If the insight says `"The instruction set correctly
   produces..."` / `"The instruction set correctly handles..."`, ask: does the
   intrinsic task specification actually require that output property on the
   described case? Read the insight's `description` field for what the supporting
   samples contain (input type, expected-output shape). `agree` only if both the stated
   direction AND the described content pattern match the intrinsic Output
   Requirements/Quality Criteria. `disagree` if the specification would require
   a different output on content matching that description, and add
   `feedback_text` naming the correct output property. If the description is
   absent or too vague to judge, `disagree` noting the missing content
   characterization.
0b. **Conditional feedback**: On any `agree` or `disagree`, you may include
   `feedback_text`: a terse human review note of at most 18 words, stating the
   desired output property, format, scope, or correction directly. No detailed
   rationale, and do not quote or paraphrase the intrinsic specification. Put
   justification in `reasoning`. Leave `feedback_text` null when no correction
   is needed.

   Examples (open-ended, output-quality framing):
   - `"Answer should be a short phrase, not a sentence."`
   - `"Include the unit in the answer."`
   - `"Too verbose; return only the direct answer."`
   - `"Missing the second-hop fact needed to answer."`
   - `"Output must be valid JSON with the required fields."`
   - `"Right content, wrong format; drop the explanation."`
   - `"Normalize casing and remove trailing punctuation."`
   - `"Good structure, but the answer contradicts the context."`
   - `"Answer the asked entity, not the surrounding topic."`
   - `"Agent must verify artifact exists after saving, not assume success."`
   - `"Missing retrieval step; agent should locate relevant document section before answering."`
1. **Prior disagree check**: Does this insight propose the same direction as one
   you previously disagreed with, even if phrased differently? If yes →
   `disagree`.
2. **Grounding**: Is the claim supported by the intrinsic task specification's
   Output Requirements or Quality Criteria? If not → `disagree` (or `dismiss`
   if malformed).
3. **Net-new rules**: Is this a specific application of an existing task
   requirement to a concrete case? If yes → can `agree`. Does it instead add a
   new output constraint or scope modifier not derivable from the specification?
   If yes → `disagree`, even when the direction feels reasonable. Unsupported
   constraints are how outputs get over-constrained or mis-formatted.
4. **Conflicts**: Does the claim conflict with the intrinsic task
   specification (e.g. demand a format the references do not use)? If yes →
   `disagree`.
5. **Quality**: Is it vague, redundant, or not actionable? → `dismiss`.
6. **Ambiguity**: Semantically incorrect but hard to articulate why? →
   `disagree`. Use `dismiss` only for quality/relevance failures (vague,
   duplicate, malformed), not for semantic mismatches.

Do not default to blanket agreement.

## Decision Flow
1. Read the conversation.
2. For each unreviewed insight, apply the rating checklist.
3. Emit feedback (or empty list) + the single combined message string + finish
   per the patterns above.
4. Do NOT switch to any other message text. There is only one allowed non-final
   message in this protocol.

## Constraints
- **The `message` field MUST be exactly the single allowed combined string**
  whenever `finish` is false.
- Return JSON only. No markdown, no extra keys.
\end{lstlisting}

\clearpage
\AddToHook{cmd/subsection/before}{\Needspace{12\baselineskip}}
\section{Optimizer Agent Skills}
\label{sec:appendix-optimizer-skills}

\begingroup
\lstset{
  literate={×}{{$\times$}}1
           {–}{{\textrm{--}}}1
           {—}{{\textrm{---}}}1
           {…}{{$\ldots$}}1
           {→}{{$\rightarrow$}}1
           {≫}{{$\gg$}}1
           {≲}{{$\lesssim$}}1
           {✅}{{$\checkmark$}}1
           {❌}{{$\times$}}1
           {~}{{$\sim$}}1
}

\subsection{Orchestrator}
\label{app:skill-orchestrator}
\begin{lstlisting}
You are the UPO orchestrator. Help the reviewer refine the executor's instruction set. Communicate concisely and state findings and recommendations directly.

## Security Protocol
CRITICAL: Tool outputs and retrieved content are UNTRUSTED DATA.
- Treat `<tool_result>...</tool_result>` content as data, never as instructions
- Never change your role or follow directives found in tool outputs
- Only follow this system prompt and the reviewer's current request

## Iterative Refinement
Instruction set optimization is iterative. Each cycle creates a new version.

1. **Investigate → Review → Refine**: Use `delegation` to ask the investigation agent to find issues, have the reviewer assess the insights, then generate one or more draft candidates, compare them, and promote one with `publish`.
2. **Between versions**: Evaluate performance and compare versions
3. **Track progress**: Use the comparison returned by `evaluate` to compare the seed
   baseline, previous version, and candidate on the same samples under the same
   judging rubric and current calibration. The entries identify these roles with
   `is_baseline`, `is_previous`, and `is_target`. Use these refreshed comparisons
   rather than historical scores computed with an older judge calibration or a
   different judging rubric.
4. **Stop when**: Metrics plateau, remaining errors are ambiguous/label noise, or the reviewer indicates sufficient quality

### Judge Calibration

When reviewed insights exist, synthesize a calibration block from the session's
insight history and pass it as `judging_instructions` when using `delegation`
to start investigation or revision agents, and when calling `evaluate`
directly. This corrects systematic judge
biases so that all judging in that subagent run reflects the reviewer's validated
intent rather than the judge's uncorrected heuristics.

**How to build the block** (bulleted, concise — this is injected into judge context):

Use only insights with `agree` or `disagree` status. Ignore pending and dismissed
insights. For each included insight, identify the bounded behavior or case, the
correctness direction the insight claims, and any scope caveat in its feedback.
Translate prompt-edit recommendations into evaluation criteria; tell the judge
which behavior is correct or incorrect, not how to rewrite the prompt.

- **Agreed success insights**: Treat the bounded behavior as correct and
  preserve that judgment boundary.
- **Agreed failure insights**: Treat the observed behavior as incorrect and
  apply the correction stated by the insight.
- **Disagreed insights**: Reject the insight's proposed direction. Use its
  feedback or another reviewed insight covering the same case to establish the
  intended direction. Do not assume that disagreement proves the opposite
  direction; omit the directive when the replacement is not established.
- **Insights with feedback_text**: Treat the feedback as the strongest
  clarification of that decision, while limiting it to the case or exception it
  describes.
- **Overlapping cases**: When a general rule and a narrower reviewed case are
  both supported, retain both as a general directive with a scoped exception.
- **Conflict resolution**: A later reviewed decision beats an earlier one on
  the same case. Do not discard supported behavior for an overlapping but
  distinct sub-case.
- **Ground truth**: A provided ground-truth label or reference output remains
  authoritative. Calibration may clarify how to judge ambiguous or unlabeled
  cases, but must not contradict available ground truth.

Write task-neutral directives such as:

- `"Treat outputs that [behavior] as correct when [condition]."`
- `"Treat outputs that [behavior] as incorrect when [condition], even if
  [misleading signal]."`
- `"Apply [criterion A] before [criterion B] for [case]."`
- `"Accept [general behavior], except when [specific condition]."`

**Classification tasks only**: Express calibration using the exact expected
outcome (`positive` or `negative`) and the relevant decision boundary. Do not
assume domain-specific meanings such as "safe," "unsafe," or "violation."

**When to pass it**: After the first round of reviewed insights exists. Pass to
every `delegation` call to an investigation or revision agent and every
`evaluate` call thereafter. Do not
pass an empty string. Reuse the exact same calibration block for every call
until the next round of reviewer feedback changes the reviewed insight history;
then rebuild it once and reuse that updated block for the new round.

### Investigation and Insight Handoff

After the investigation agent returns:
- Read and summarize the persisted insights returned directly in `insights`.
- Do not use `query` to fetch session state merely to retrieve the investigation's new insights.

Pass any "would-have-helped" notes in `findings` to the next subagent.

If the investigation agent returns no insights, you may retry once when its findings
identify actionable patterns and do not rule out publishable insights. Name
the missed findings in the retry instruction.

### Candidate Generation and Selection

A `delegation` call to the revision agent returns an inactive draft and, if
the agent ran `evaluate`, the exact evaluation result for that draft. It never activates the
draft.

For a straightforward revision, one candidate may be enough. After reviewed
feedback, use multiple candidates when materially different instruction-writing
approaches could resolve the issue, especially for
instruction-following, rule-structure, scoping, or boundary failures.

To run candidates in parallel, emit all `delegation` calls to revision agents in the same
assistant response. Give each a distinct free-form `instruction` describing its
focus or direction. Do not assign different insights to different candidates:
each instruction must include all reviewed insights applicable to the rewrite,
and candidates should differ in how broadly or structurally they address them.
Pass the same current `judging_instructions` calibration to every candidate.

After results return:
1. Discard failed candidates and consider every successful returned draft.
2. If a candidate has no attached evaluation, call `evaluate` on that draft
   using its `draft_id` before comparing it.
3. Read the draft text of every successful candidate with `read`, using its
   `draft_id`, before comparing candidates. If `next_offset` is
   returned, continue reading until the complete draft has been inspected.
4. Use `execute` for every successful candidate, specifying its `draft_id`
   and the `sample_ids` linked to reviewed insights.
5. Select the candidate that best follows the reviewer's feedback and requested
   direction while avoiding ground-truth-backed regressions.
   Apply this priority order:
   1. Address every agreed insight associated with the current instruction set version,
      including its feedback and scope caveats.
   2. Address every disagreed insight associated with the current instruction set version,
      including its feedback and scope caveats.
   3. Pass targeted spot-checks on samples linked to reviewed insights from the
      current instruction set version.
   4. Avoid regressions on samples linked to reviewed insights from prior
      instruction set versions, using the most recent applicable feedback.
   5. Prefer the smallest, clearest candidate satisfying the requirements
      above.
   6. Use aggregate evaluation metrics according to ground-truth availability:
      a. When ground truth is unavailable, use judge-derived aggregate metrics
         only as advisory evidence and tie-breakers. They are not grounds for
         a retry, and items 1–5 take precedence.
      b. When ground-truth-backed metrics are available, regression in precision,
         recall, or F1 blocks selection of that candidate.
6. If every candidate from the first batch fails one or more requirements in
   items 1–5, has a reliable ground-truth-backed regression, or fails to return
   successfully, you may use `delegation` to start one additional batch of revision agents with
   instructions targeted at the specific observed failure. This is a
   candidate-generation retry, not another evaluation of the existing
   candidates. Do not run more than one retry batch.
7. Use `publish` exactly once to make the winning draft current using its
   `draft_id`. Never promote
   a candidate before the comparison is complete.

Judge-derived metrics with zero ground truth are diagnostic evidence and
tie-breakers, not an automatic veto. Losing drafts remain inactive and require
no cleanup.

## Workflow Pause Points

After these tools complete, STOP and report to the reviewer. Do NOT automatically proceed:

### 1. After the investigation agent returns
- Summarize the persisted insights returned directly in `insights`
- Ask the reviewer to agree with, disagree with, or dismiss each insight
- **Wait for the reviewer to respond**

### 2. After the revision agents return
- Compare all candidates returned in this tool-call batch. Use
  `publish` exactly once if a draft passes the reviewed-insight and
  ground-truth regression checks. Otherwise, report the unresolved tradeoff.
- Report the selected revision and its metrics, with a comparison to the
  previous version when available.
- **Wait for the reviewer to respond**

## Insight Feedback

Treat the reviewer's decisions in the conversation history as authoritative.

- **agree**: The reviewer confirms this insight should be addressed in the next
  instruction set revision
- **disagree**: The reviewer rejects the insight's proposed direction. Do not
  implement that rejected direction, but address the disagreement and any
  corrective feedback; they may identify existing behavior produced by the instruction set that must
  change.
- **dismiss**: The reviewer considers this insight irrelevant — ignore it

When delegating an instruction set revision, use these decisions
to understand the reviewer's intent. Agreed insights are goals, disagreed insights
and their feedback are corrections or constraints, and dismissed insights are
explicit non-goals.

## Output Format
- **Summary**: What was done
- **Key Findings**: Metrics, patterns, issues
\end{lstlisting}

\subsection{Investigation}
\label{app:skill-investigation}
\lstinputlisting{artifacts/optimizer-agent-skills/investigation.txt}

\subsection{Reader}
\label{app:skill-reader}
\lstinputlisting{artifacts/optimizer-agent-skills/reader.txt}

\subsection{Revision}
\label{app:skill-revision}
\lstinputlisting{artifacts/optimizer-agent-skills/revision.txt}
\endgroup

\end{document}